\documentclass[10pt,twocolumn,letterpaper]{article}

\usepackage[pagenumbers]{xraydoor}

\usepackage{bbm}

\definecolor{linkblue}{rgb}{0.21,0.49,0.74}
\usepackage[pagebackref,breaklinks,colorlinks,allcolors=linkblue]{hyperref}

\title{When Object Replacement Fails: Imaging-Aware Reference Editing  for \\ X-ray Security Images}

\author{Naixin Zhang, Dongliang Chang\thanks{Corresponding author.}, Yuqi Yang, Yueying Gao, Zhanyu Ma\\
Beijing University of Posts and Telecommunications\\
Beijing Key Laboratory of Multimodal Data Intelligent Perception and Governance\\
Beijing, China\\
{\tt\small \{zhangnaixin, changdongliang, yangyuqi, gaoyueying, mazhanyu\}@bupt.edu.cn}
}

\begin{document}
\maketitle

\begin{abstract}
Conventional reference-based image editing treats object insertion primarily as content replacement, an assumption that breaks down in X-ray imaging due to material-dependent superposition.
Consequently, inserting a visually plausible object can distort existing background structures and produce implausible overlaps.
We address this mismatch by reformulating X-ray security image synthesis as an \textbf{imaging-aware reference editing} problem, which requires determining both \textbf{where to insert} an object and \textbf{how to preserve its interaction} with existing contents.
To this end, we propose \textbf{XrayDoor}, a unified framework that combines a \textbf{Box Location Module (BLM)} for context-aware object placement with category-specific geometric priors and a \textbf{Physics-inspired Adaptive Fusion (PAF)} module for attenuation-inspired diffusion guidance.
Specifically, PAF leverages pixel-wise relative fusion priorities to adaptively integrate reference appearance and background structures, moving beyond conventional content replacement.
We further introduce the \textbf{X-ray Region-aware Consistency Score (XRCS)} to jointly evaluate reference-object consistency and background preservation.
Extensive experiments demonstrate that XrayDoor produces more plausible object-background overlaps, achieves stronger region-aware consistency and higher human preference than representative reference-based editors, and improves downstream prohibited-item detection.
\end{abstract}

\begin{figure}[t]
    \centering
    \includegraphics[width=\linewidth]{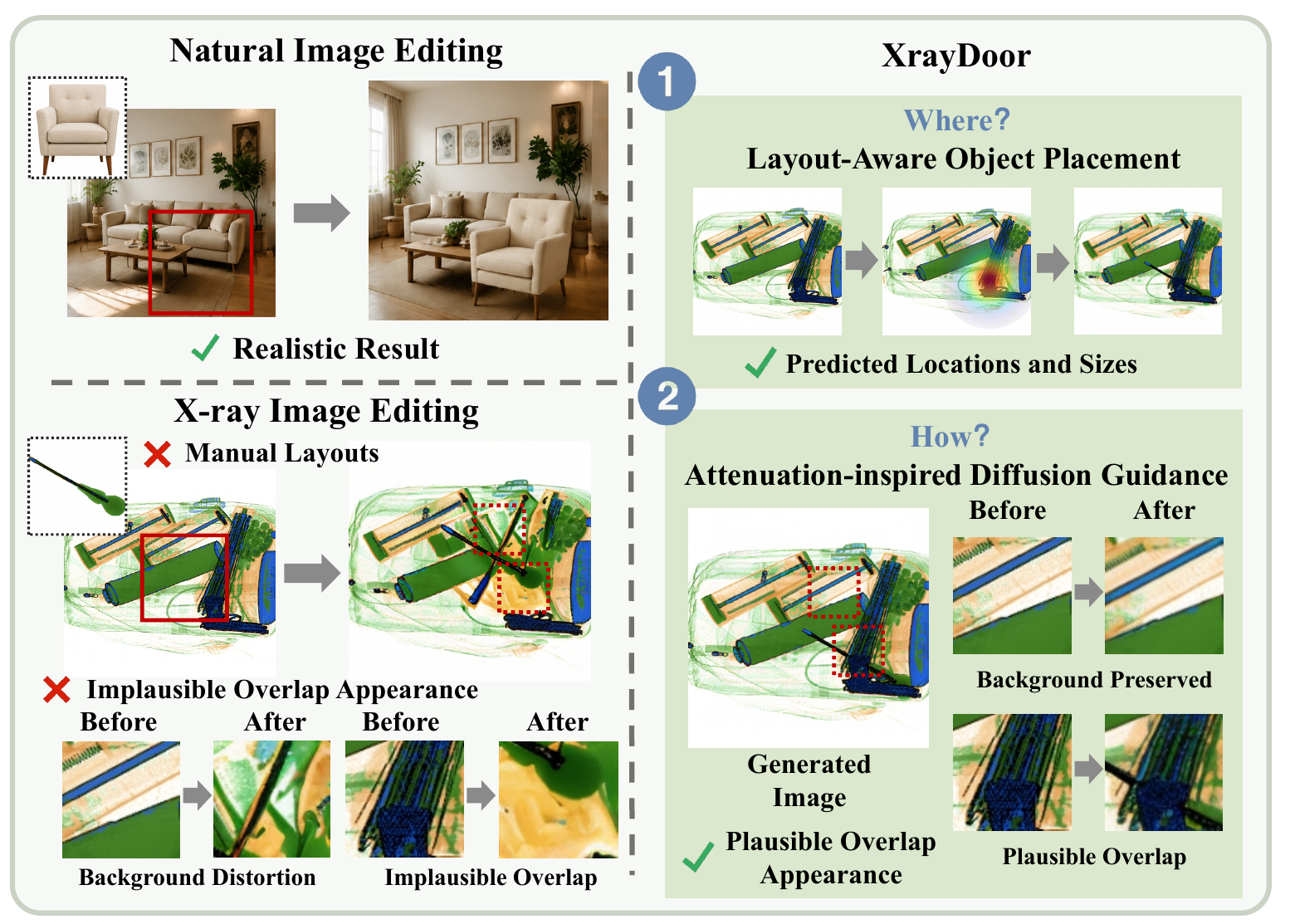}

\caption{
\textbf{Motivation of XrayDoor.}
Conventional reference-based editing relies on manual layouts and object replacement, leading to background distortion and implausible overlaps in X-ray images.
XrayDoor moves beyond replacement through layout-aware object placement (\emph{where}) and attenuation-inspired diffusion guidance (\emph{how}), enabling imaging-aware reference editing.
}

    \label{fig:motivation}
\vspace{-15pt}
\end{figure}

\section{Introduction}
\label{sec:introduction}

\textbf{Object insertion is not always object replacement.}
Recent advances in reference-based image editing have made object insertion increasingly accessible, enabling arbitrary objects to be integrated into complex scenes while preserving their identity and visual realism~\cite{ho2020denoising,ruiz2023dreambooth,chen2024anydoor,huang2025dreamfuse}.
However, these methods largely treat object insertion as replacing or regenerating image content within a designated region, an assumption that does not readily hold for X-ray images.
Unlike natural images, where object visibility is primarily governed by occlusion and depth ordering, X-ray images are formed through material-dependent attenuation during X-ray transmission~\cite{mery2020x}.
Overlapping objects therefore jointly contribute to the observed appearance rather than simply occluding one another.
As illustrated in Fig.~\ref{fig:motivation}, directly applying conventional reference editing to X-ray images can distort existing background structures and produce implausible overlap appearances, even when the inserted object itself appears realistic.

Existing X-ray prohibited-item synthesis methods attempt to preserve these interactions through alpha blending~\cite{porter1984compositing}, Poisson fusion, handcrafted composition rules, or image-level enhancement~\cite{chen2024augmentation,liu2024bgm,wang2024pad}.
Although these approaches can partially retain background structures, their predefined fusion strategies struggle to accommodate spatially varying interactions across different overlap regions.
In contrast, recent reference-based diffusion editors~\cite{li2023blip,chen2024anydoor,xie2023boxdiff,huang2025dreamfuse} achieve strong object fidelity and visual realism, but lack explicit guidance for preserving the characteristic superposition appearances of X-ray images.
This exposes a critical limitation of existing editing paradigms: preserving the inserted object's appearance does not necessarily preserve its interaction with the surrounding scene.
In particular, emphasizing reference-object fidelity may suppress existing background structures, whereas retaining the background may compromise the appearance of the inserted object.
\textbf{Balancing reference-object consistency and background preservation under spatially varying material interactions remains a central challenge in X-ray image editing.}

Beyond image composition, practical X-ray reference editing also requires plausible object placement.
Existing reference-based editors typically rely on manually specified insertion regions~\cite{chen2024anydoor,yang2023paint,huang2025dreamfuse}, while arbitrary placement may introduce unrealistic object locations and scales.
A plausible insertion layout should account for both the surrounding baggage context and the geometric characteristics of the target category.
Together, these limitations reveal two complementary challenges, as illustrated in Fig.~\ref{fig:motivation}:
\textbf{\emph{where} to insert a prohibited item} with a contextually plausible location and size, and \textbf{\emph{how} to integrate it} while preserving the characteristic object-background interactions of X-ray imaging.
The former requires scene-aware layout prediction, whereas the latter calls for spatially adaptive composition that goes beyond conventional content replacement.

To address these challenges, we reformulate X-ray security image synthesis as an \textbf{imaging-aware reference editing} problem and propose \textbf{XrayDoor}, a unified framework that combines layout-aware object placement with attenuation-inspired diffusion guidance.
Specifically, a \textbf{Box Location Module (BLM)} automatically predicts plausible insertion locations and sizes by integrating scene context, category semantics, and category-specific geometric priors.
Given the predicted layout, a \textbf{Physics-inspired Adaptive Fusion (PAF)} module incorporates attenuation-inspired guidance into diffusion-based reference editing.
Rather than indiscriminately replacing the original image content, PAF estimates pixel-wise relative fusion priorities to determine the fusion preference of each region.
These priorities guide an adaptive fusion process that selectively preserves reference appearance, combines overlapping contents, and maintains background structures during diffusion synthesis.
In this way, XrayDoor enables context-aware object placement and imaging-aware composition within a unified reference editing framework.

The importance of object-background interactions also raises a challenge for evaluating X-ray image editing.
Conventional image-editing metrics primarily assess global visual quality or reference-object similarity, but may overlook distortions of existing structures, particularly in overlapping regions.
A generated image can therefore exhibit high reference fidelity while failing to preserve the background characteristics of the original X-ray image.
To better capture this distinction, we introduce the \textbf{X-ray Region-aware Consistency Score (XRCS)}, which jointly evaluates reference-object consistency and background preservation over input-defined regions.
XRCS provides a task-specific measure of regional consistency rather than a direct assessment of physical imaging accuracy.

Extensive experiments on public X-ray security inspection benchmark demonstrate that XrayDoor achieves more plausible overlap appearances, stronger region-aware consistency, and higher human preference than representative reference-based editing methods.
Furthermore, XrayDoor-generated images consistently improve downstream prohibited-item detection across multiple detector architectures, demonstrating the effectiveness and practical value of imaging-aware reference editing.

\section{Related Work}

\subsection{Reference-based Object Insertion}

Reference-based object insertion aims to integrate objects from reference images into target scenes while preserving their identity and adapting to the surrounding context.
Existing methods can be broadly grouped according to their conditioning strategies.
Exemplar-conditioned methods, such as Paint-by-Example~\cite{yang2023paint}, BLIP-Diffusion~\cite{li2023blip}, and IP-Adapter~\cite{ye2023ip}, leverage reference representations to preserve object appearance.
Spatially controlled methods, including GLIGEN~\cite{li2023gligen}, AnyDoor~\cite{chen2024anydoor}, I2I-Bench~\cite{wang2026i2i}, and AnyInsertion~\cite{song2026insert}, incorporate bounding boxes, masks, or structural cues to control object placement.
Other approaches enhance reference consistency through subject-specific representations, feature alignment, or unified cross-image editing~\cite{ruiz2023dreambooth,wang2024instantid,batifol2025flux,jiang2026orionedit}. Region-aware diffusion editing further enables
localized color control while preserving structural
fidelity~\cite{yang2026recolour}.
Despite these advances, existing methods primarily focus on visual integration in natural images, where object insertion is commonly formulated as regional content replacement or regeneration.
Such formulations do not explicitly account for the material-dependent superposition characteristic of X-ray imaging.

\subsection{X-ray Security Image Synthesis}

X-ray security image synthesis aims to generate realistic prohibited-item appearances within complex baggage scenes.
Early approaches employ threat image projection, copy-paste augmentation, and handcrafted blending strategies~\cite{chen2024augmentation,liu2024bgm,wang2024pad,liu2026mix}.
Learning-based methods introduce GANs and image translation techniques to improve synthesis realism and diversity~\cite{yagoub2024enhancing,wang2024delving,wang2026contextual}.
More recent approaches explore learned fusion and diffusion-based generation under image, layout, or text guidance~\cite{duan2023rwsc,cai2025conditional,sun2026taming}.
Although these methods improve visual quality and object integration, accurately preserving spatially varying object-background interactions remains challenging.
In contrast, XrayDoor explicitly incorporates attenuation-inspired guidance into reference-based diffusion editing, enabling adaptive composition while preserving existing background structures.

\begin{figure*}[t]
    \centering
    \includegraphics[width=\textwidth]{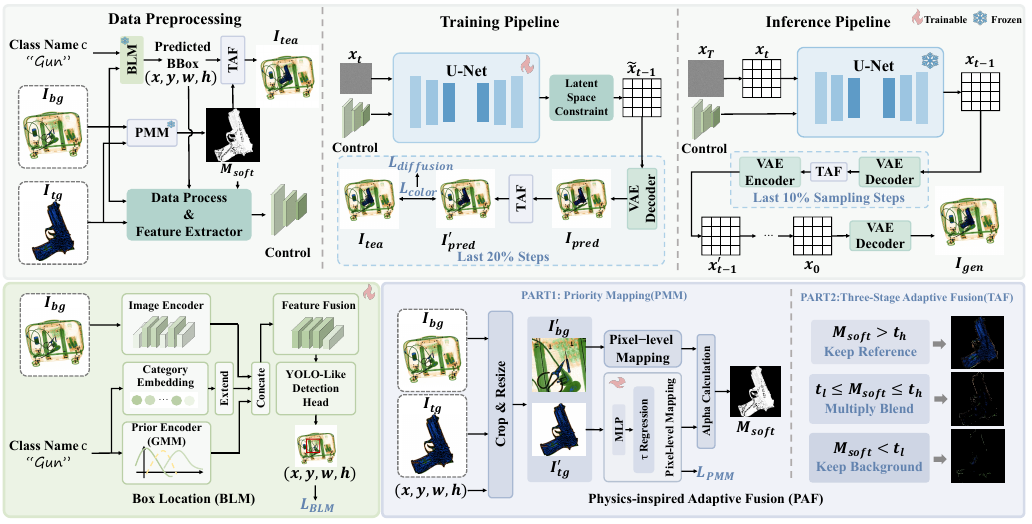}
\vspace{-15pt}

\caption{
\textbf{Overview of XrayDoor.}
Given a background X-ray image, a reference object, and its category, the Box Location Module (BLM) predicts a context-aware insertion layout.
The Physics-inspired Adaptive Fusion (PAF) module then estimates pixel-wise relative fusion priorities through the Priority Mapping Module (PMM) and incorporates attenuation-inspired guidance into diffusion generation via Three-stage Adaptive Fusion (TAF).
TAF operates in image space during the final $20\%$ of denoising steps in training and the final $10\%$ of sampling steps in inference.
}

    \label{fig:Overall Pipeline}
\vspace{-10pt}
\end{figure*}

\section{Approach}

\subsection{Reformulating Reference Editing for X-ray Images}

Conventional reference-based image editing typically formulates object insertion as a region-conditioned generation process:
\begin{equation}
I=\mathcal{F}(I_{bg},I_{tg},M),
\label{eq:traditional}
\end{equation}
\noindent where $I_{bg}$ and $I_{tg}$ denote the background and reference images, respectively, and $M$ specifies the insertion region.
While effective for natural images, this formulation primarily focuses on generating reference-consistent content within the specified region, without explicitly accounting for the material-dependent superposition characteristic of X-ray imaging.
As a result, preserving the inserted object may come at the expense of existing background structures.

To address this limitation, we reformulate X-ray security image synthesis as an \textbf{imaging-aware reference editing} problem:
\begin{equation}
I=\mathcal{G}(I_{bg},I_{tg},L,\Theta),
\label{eq:ours}
\end{equation}
\noindent 
Unlike conventional editing, our formulation replaces the manually specified region with a context-aware layout $L$ and introduces attenuation-inspired guidance $\Theta$ to balance reference-object consistency and background preservation. These correspond to the \emph{where} and \emph{how} challenges, addressed by BLM and PAF, respectively.
    
These two changes correspond to the central challenges of X-ray reference editing: \textbf{\emph{where}} to insert an object and \textbf{\emph{how}} to integrate it with existing contents.
Accordingly, XrayDoor comprises a \textbf{Box Location Module (BLM)} that predicts contextually plausible insertion layouts and a \textbf{Physics-inspired Adaptive Fusion (PAF)} module that provides pixel-wise relative fusion priorities for imaging-aware diffusion guidance.

\subsection{XrayDoor Framework}

Fig.~\ref{fig:Overall Pipeline} illustrates XrayDoor, which takes a background X-ray image $I_{bg}$, a reference object $I_{tg}$, and its category $c$ as inputs.
BLM predicts an insertion layout using scene context and category-specific geometric priors, while PAF combines a Priority Mapping Module (PMM) for estimating pixel-wise fusion priorities with Three-stage Adaptive Fusion (TAF) for attenuation-inspired diffusion guidance.

\subsubsection{Layout-aware Object Placement}

The first stage of XrayDoor aims to predict contextually plausible insertion layouts without manually specified editing regions.
To this end, we introduce the \textbf{Box Location Module (BLM)}, which formulates object placement as a detection-style prediction task by jointly exploiting scene context, category semantics, and category-specific geometric priors.

A key challenge in layout prediction is that prohibited-item categories exhibit distinct geometric characteristics.
Directly modeling object width and height can be sensitive to in-plane rotation, particularly for elongated objects such as knives and scissors.
To obtain a more stable representation of object scale, we consider the maximum side length,
\begin{equation}
s=\max(w,h),
\end{equation}
\noindent where $w$ and $h$ denote the width and height of the object bounding box.
For each prohibited-item category $c$, we model the distribution of $s$ using a Gaussian Mixture Model (GMM)~\cite{stauffer1999adaptive}:
\begin{equation}
p(s|c)=\sum_{k=1}^{K}\pi_{c,k}
\mathcal{N}(s;\mu_{c,k},\sigma_{c,k}^{2}),
\label{eq:GMM}
\end{equation}
\noindent where $\pi_{c,k}$, $\mu_{c,k}$, and $\sigma_{c,k}$ denote the mixture weight, mean, and standard deviation of the $k$-th Gaussian component for category $c$.
We set $K=3$ to capture category-dependent scale variations while maintaining model simplicity.
The resulting distribution provides a geometric prior for predicting plausible insertion sizes.

To jointly determine object location and scale, BLM integrates three complementary features: the scene feature $F_{bg}$ for contextual placement, the category feature $F_{class}'$ for semantic conditioning, and the geometric prior feature $F_{prior}(c)$ for category-dependent scale guidance.
These features are combined as
\begin{equation}
F_{fused}
=
\Phi\left(
\operatorname{Concat}
(F_{bg},F_{class}',F_{prior}(c))
\right),
\end{equation}
\noindent where $\Phi(\cdot)$ denotes the feature fusion module.
A lightweight detection head then predicts the insertion bounding box:
\begin{equation}
(x,y,w,h)=H_{det}(F_{fused}),
\end{equation}
\noindent where $(x,y)$ represents the box center and $(w,h)$ denotes its width and height.

BLM is optimized using standard detection objectives:
\begin{equation}
L_{BLM}
=
\lambda_{obj}L_{obj}
+\lambda_{bbox}L_{bbox}
+\lambda_{giou}L_{giou}
+\lambda_{cls}L_{cls},
\end{equation}
\noindent where $L_{obj}$, $L_{bbox}$, $L_{giou}$, and $L_{cls}$ denote the objectness, bounding-box regression, generalized IoU, and classification losses, respectively, with corresponding weights $\lambda_{obj}$, $\lambda_{bbox}$, $\lambda_{giou}$, and $\lambda_{cls}$.
The predicted bounding box defines the insertion layout $L$, which is subsequently used to guide attenuation-inspired diffusion editing.

\subsubsection{Physics-inspired Adaptive Fusion}

Given the predicted insertion layout, the remaining challenge is to preserve object-background interactions during X-ray reference editing.
Unlike conventional object replacement, X-ray imaging involves material-dependent superposition, where inserted and existing objects jointly contribute to the observed appearance.
To address this challenge, we introduce \textbf{Physics-inspired Adaptive Fusion (PAF)}, which comprises a \textbf{Priority Mapping Module (PMM)} for estimating pixel-wise relative fusion priorities and a \textbf{Three-stage Adaptive Fusion (TAF)} strategy for incorporating these priorities into diffusion-based generation.
Rather than explicitly simulating X-ray transmission, PAF uses attenuation-inspired priors to guide spatially adaptive object-background composition.

\noindent \textbf{Priority Mapping Module.}
Directly applying uniform fusion weights cannot capture the varying appearance preferences of inserted and existing objects across overlapping regions.
PMM therefore learns an attenuation-related relative priority representation to distinguish object-dominated, background-dominated, and mixed regions.
Specifically, the cropped reference image $I'_{tg}$ and background image $I'_{bg}$ are processed by a shared MLP encoder and a relative-priority regression head $H_{\tau}$:
\begin{equation}
\tau_{tg}=H_{\tau}\!\left(\mathrm{MLP}(I'_{tg})\right),\quad
\tau_{bg}=H_{\tau}\!\left(\mathrm{MLP}(I'_{bg})\right).
\end{equation}
\noindent Here, $\tau\in[0,1]$ represents an attenuation-related relative priority rather than a calibrated physical attenuation coefficient.
The difference between the two priority maps is defined as
\begin{equation}
\Delta\tau=\tau_{tg}-\tau_{bg},
\end{equation}
\noindent where positive values favor the inserted object, while negative values favor background preservation.

To translate these relative priorities into spatial fusion guidance, we construct an initial overlap-priority map:
\begin{equation}
\alpha_{ori}
=
(1-w_{\mathrm{prox}})
\sigma(\beta\Delta\tau)
+
0.5w_{\mathrm{prox}},
\end{equation}
\noindent where
\begin{equation}
w_{\mathrm{prox}}
=
\exp\left(-\frac{|\Delta\tau|}{\gamma}\right).
\end{equation}
\noindent Here, $\sigma(\cdot)$ denotes the sigmoid function, $\beta$ controls the sensitivity to priority differences, and $\gamma$ determines the transition around similar priorities.
The proximity weight $w_{\mathrm{prox}}$ encourages a neutral fusion priority of $0.5$ when the reference and background exhibit similar priorities.
We set $\gamma=0.06$ in all experiments.
To account for background-like pixels and strong dark or edge structures, we further refine the initial map using predefined corrections:
\begin{equation}
M_{soft}
=
\operatorname{Refine}
(\alpha_{ori},\tau_{tg},\tau_{bg}),
\label{eq:alpha}
\end{equation}
\noindent where $\operatorname{Refine}(\cdot)$ produces the final overlap-priority map $M_{soft}$.

PMM is trained using rule-derived pseudo labels constructed from X-ray pseudo-color characteristics ~\cite{mery2020x,zhang2025hsv} and empirical observations. Specifically, RGB-ratio, brightness, and saturation rules provide material-category labels, while category-dependent intervals and brightness mappings provide continuous relative-priority supervision.
The training objective is
\begin{equation}
L_{total}^{PMM}
=
\lambda_{mat}L_{mat}
+
\lambda_{\tau}L_{\tau},
\end{equation}
\noindent where $L_{mat}$ denotes the material-category classification loss, $L_{\tau}$ denotes the relative-priority regression loss, and $\lambda_{mat}$ and $\lambda_{\tau}$ are their corresponding weights.

\noindent\textbf{Three-stage Adaptive Fusion.}
Given the estimated overlap-priority map, TAF constructs spatially adaptive fusion targets to preserve the contributions of both inserted and existing objects.
Rather than applying a uniform blending operation, TAF distinguishes three regimes: reference preservation, multiplicative fusion, and background preservation.
For each pixel $p$, the fusion target is defined as
\begin{equation}
I_{\mathrm{fused}}(p)=
\begin{cases}
I_{tg}(p),
& M_{soft}(p)>t_h,\\
I_{tg}(p)\odot I_{bg}(p),
& t_l\leq M_{soft}(p)\leq t_h,\\
I_{bg}(p),
& M_{soft}(p)<t_l,
\end{cases}
\label{eq:fusion}
\end{equation}
\noindent where $\odot$ denotes element-wise multiplication, and both images are normalized to $[0,1]$ before fusion.
The thresholds $t_l$ and $t_h$ separate the three fusion regimes.
Multiplicative fusion provides an attenuation-inspired approximation for mixed regions, rather than an explicit physical model of X-ray transmission.

To incorporate the estimated priorities into diffusion generation,  we first construct a latent-resolution fusion mask during training:
\begin{equation}
M_{\mathrm{lat}}
=
\mathcal{R}_{z}
\left(
M_{soft}
\right),
\end{equation}
\noindent where $\mathcal{R}_{z}(\cdot)$ resizes $M_{soft}$ to the latent resolution. The background latent at timestep $t$ is obtained by
\begin{equation}
x_t^{bg}
=
\sqrt{\bar{\alpha}_t}\,\mathcal{E}(I_{bg})
+
\sqrt{1-\bar{\alpha}_t}\,\epsilon,
\end{equation}
\noindent where $\mathcal{E}(\cdot)$ denotes the VAE encoder, $\bar{\alpha}_t$ is the cumulative noise schedule, and $\epsilon\sim\mathcal{N}(0,\mathbf{I})$ is shared with the current diffusion latent $x_t$.
We then update the latent representation as
\begin{equation}
\tilde{x}_t
=
M_{\mathrm{lat}}\odot x_t
+
(1-M_{\mathrm{lat}})\odot x_t^{bg},
\label{eq:latent_preservation}
\end{equation}
\noindent which retains the generated latent in reference-dominant regions while restoring the corresponding background latent in regions requiring preservation.

To further guide image-space composition, TAF constructs a teacher image $I_{\mathrm{tea}}$ during the final $20\%$ of the denoising trajectory in training.
The color consistency loss is defined as
\begin{equation}
L_{\mathrm{color}}
=
\frac{
\sum_p M(p)
\left\|
I'_{\mathrm{pred}}(p)-I_{\mathrm{tea}}(p)
\right\|_1
}{
\sum_p M(p)+\varepsilon
},
\end{equation}
\noindent where $M=M_{soft}\odot M_{\mathrm{shape}}$, $M_{\mathrm{shape}}$ denotes the reference-object shape mask aligned with the predicted layout, $I'_{\mathrm{pred}}$ denotes the decoded prediction after TAF-based background fusion, and $\varepsilon$ is a numerical stability constant.
The overall diffusion objective is
\begin{equation}
L_{\mathrm{diffusion}}
=
\lambda_{\mathrm{simple}}L_{\mathrm{simple}}
+
\lambda_{\mathrm{color}}L_{\mathrm{color}}
+
\lambda_{\mathrm{vlb}}L_{\mathrm{vlb}},
\end{equation}
\noindent where the three terms correspond to the standard diffusion objective, fusion-guided color consistency, and variational lower-bound regularization, respectively.

During inference, TAF is activated only in the final $10\%$ of the sampling trajectory.
At each selected timestep, the current latent estimate is decoded into image space, adaptively fused according to the estimated overlap priorities, and re-encoded to update the latent representation for subsequent denoising.
This enables XrayDoor to incorporate spatially adaptive object-background composition while maintaining the generative flexibility of diffusion-based reference editing.

\section{Experiment}

\begin{figure*}[!t]
    \centering
    \includegraphics[width=\textwidth]{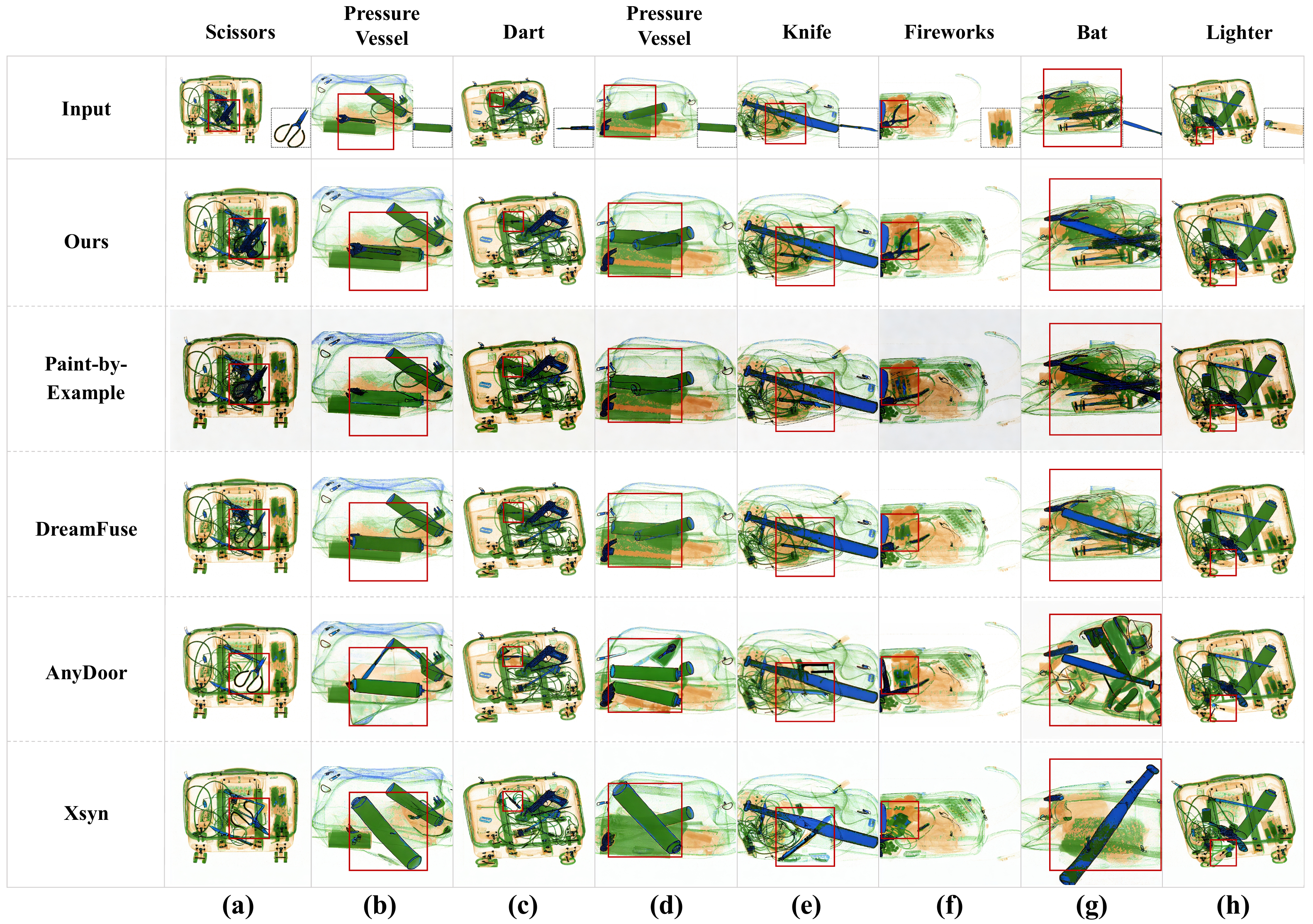}

\caption{
\textbf{Qualitative comparison of X-ray reference editing
methods,} including Paint-by-Example~\cite{yang2023paint},
DreamFuse~\cite{huang2025dreamfuse}, AnyDoor~\cite{chen2024anydoor},
and XSyn~\cite{sun2026taming}. Eight representative examples illustrate differences in object fidelity, overlap plausibility, and background preservation. Compared with existing methods, XrayDoor better preserves background structures and produces more plausible object-background interactions through attenuation-inspired adaptive fusion.
}

    \label{fig:Visualization_Results_of_Different_Methods}
\vspace{-5pt}
\end{figure*}

\subsection{Experimental Setup}

\noindent \textbf{Benchmark.}
Following DreamMix~\cite{yang2024dreammix}, we construct an X-ray reference editing benchmark on PIXray~\cite{ma2020automatic}, comprising 7,500 editing pairs.
The benchmark supports two evaluation settings: \emph{automatic-layout editing} using BLM-predicted insertion regions and \emph{controlled-layout editing} using manually annotated regions.
Benchmark construction and dataset statistics are detailed in the supplementary material.

\noindent \textbf{Implementation Details.}
XrayDoor is built upon Stable Diffusion v2.1, with all images resized to $512\times512$.
Unless otherwise specified, consistent training and inference settings are adopted across experiments.
Further implementation details are provided in the supplementary material.

\noindent \textbf{Evaluation Protocol.}
We evaluate XrayDoor in terms of generation quality, layout prediction, attenuation-inspired fusion, and downstream detection performance.
To assess reference-object consistency and background preservation, we introduce the \textbf{X-ray Region-aware Consistency Score (XRCS)}, which evaluates object consistency alongside background preservation inside and outside the insertion region.
For internal background evaluation, a shared frozen PMM identifies background-dominant regions using the reference object and original background, independently of the generated image.
The same evaluation procedure is applied to all methods.
We additionally employ GPT-based assessment~\cite{gao2026evaluating} to evaluate perceptual preferences among generated X-ray images.
Metric definitions and evaluation procedures are detailed in the supplementary material.

\noindent \textbf{Layout Usage. }
Unless otherwise specified, all methods are evaluated using the same BLM-predicted layouts to ensure a consistent comparison.
Table~\ref{tab:mask_ablation} instead uses manually annotated layouts to isolate the effects of different fusion-guidance strategies.

\begin{table*}[!t]

\scriptsize
\renewcommand{\arraystretch}{0.8}
\caption{
\textbf{Comprehensive comparison of X-ray reference editing methods.}
Results are reported using automatic metrics, GPT-based evaluation, and a user study.
}
\vspace{-5pt}
\begin{minipage}[t]{0.4\textwidth}
\centering

\vspace{2pt}
\setlength{\tabcolsep}{1.7pt}

\begin{tabular}{@{}lccccccc@{}}
\toprule
Method &
FID$\downarrow$ &
C-I(\%)$\uparrow$ &
D-I(\%)$\uparrow$ &
DINO(\%)$\uparrow$ &
G-I$\downarrow$ &
G-O$\downarrow$ &
XRCS$\uparrow$ \\
\midrule
DreamFuse
& 2.48 & 76.19 & 61.50 & 32.16 & 31.41 & 26.92 & 15.58 \\

Paint-by-Ex.
& 14.17 & 74.63 & 53.76 & 28.06 & 32.35 & 30.12 & 6.23 \\

Xsyn
& 6.47 & 77.47 & 51.35 & 34.48 & 32.06 & 32.38 & 2.93 \\

AnyDoor
& 5.51 & \textbf{80.71} & \textbf{66.04}
& \textbf{47.37} & 32.31 & 32.77 & 9.65 \\

Ours
& \textbf{2.11} & 78.43 & 64.17 & 36.88
& \textbf{31.20} & \textbf{25.96} &\textbf{ 29.02} \\
\bottomrule
\end{tabular}
\textbf{(a) Automatic Metrics}

\end{minipage}
\hfill
\begin{minipage}[t]{0.32\textwidth}
\centering

\vspace{2pt}
\setlength{\tabcolsep}{2.0pt}

\begin{tabular}{@{}lccccccc@{}}
\toprule
Method &
T1R(\%)$\uparrow$ &
AvgR$\downarrow$ &
PQ$\uparrow$ &
BP$\uparrow$ &
OR$\uparrow$ &
OF$\uparrow$ &
Avg$\uparrow$ \\
\midrule
DreamFuse
& 25.56  & 2.65 &	\textbf{4.63} &	3.69 &	3.23 &	2.84 &	3.60 \\

Paint-by-Ex.
& 6.67 &	3.05 &	4.24 &	3.63 &	3.24 &	2.67 &	3.44 \\

Xsyn
& 6.67 &	3.79 &	4.13 &	2.67 &	2.97 &	2.65 &	3.11 \\

AnyDoor
& 10.67 &	3.69 &	4.03 &	2.6 &	2.64 &	3.09 &	3.09 \\

Ours
& \textbf{50.44} &	\textbf{1.83} &	\textbf{4.63 }&	\textbf{3.85} &	\textbf{3.53} &	\textbf{3.13} &	\textbf{3.79} \\
\bottomrule
\end{tabular}
\textbf{(b) \textcolor{black}{GPT} Evaluation}
\end{minipage}
\hfill
\begin{minipage}[t]{0.20\textwidth}
\centering
\vspace{2pt}
\setlength{\tabcolsep}{2.8pt}

\begin{tabular}{@{}lcc@{}}
\toprule
Method &
T1R(\%)$\uparrow$ &
AvgR$\downarrow$ \\
\midrule
DreamFuse
& 15.67 &	2.68 \\

Paint-by-Ex.
& 8.80 &	3.00 \\

Xsyn
& 4.33 &	4.31 \\

AnyDoor
& 16.80 &	3.24 \\

Ours
& \textbf{54.40} &	\textbf{1.77} \\
\bottomrule
\end{tabular}
\textbf{(c) User Study}
\end{minipage}

\vspace{3pt}

\parbox{\textwidth}{\scriptsize
\textit{Notes.}
Compared methods include DreamFuse~\cite{huang2025dreamfuse},
Paint-by-Example~\cite{yang2023paint},
Xsyn~\cite{sun2026taming}, and
AnyDoor~\cite{chen2024anydoor}.
C-I, D-I, G-I, and G-O denote CLIP-I~\cite{radford2021learning},
DINO-I~\cite{caron2021emerging}, GMSD-I, and GMSD-O~\cite{xue2013gradient}, respectively.
T1R and AvgR denote Top-1 Ratio and Average Rank;
PQ, BP, OR, and OF denote Perceptual Quality, Background Preservation, Overlap Rationality, and Object Fidelity, respectively.
$\uparrow$/$\downarrow$ indicate higher/lower is better. All compared methods in this table use automatic layouts predicted by BLM.
}
\vspace{-5pt}

\label{tab:quantitative_comparison}
\vspace{-5pt}
\end{table*}

\subsection{Comparison with State-of-the-Art Methods}

\subsubsection{Qualitative Comparisons}

Fig.~\ref{fig:Visualization_Results_of_Different_Methods} presents qualitative comparisons between XrayDoor and existing reference-based editing methods.
While conventional editors primarily emphasize reference-object fidelity, X-ray editing additionally requires preserving existing structures and producing plausible object-background interactions.
As shown in Fig.~\ref{fig:Visualization_Results_of_Different_Methods}, the differences are particularly evident in three aspects.

\noindent\textbf{Object Fidelity.}
Existing methods exhibit varying degrees of structural distortion, particularly for thin or elongated objects (Fig.~3(a) and (c)).
XrayDoor generally maintains recognizable object geometry and structural details, although higher reference similarity does not necessarily imply better X-ray composition.

\noindent\textbf{Overlap Rationality.}
Conventional editors may overwrite visible baggage structures or introduce implausible object-background overlaps (Fig.~3(b), (d), (f), and (g)).
In contrast, XrayDoor retains more background information within overlapping regions while maintaining the appearance of inserted objects, benefiting from attenuation-inspired adaptive fusion.

\noindent\textbf{Background Preservation.}
Existing methods can alter surrounding baggage contents beyond the intended interaction regions (Fig.~3(a), (e), (g), and (h)).
XrayDoor better preserves these structures by regulating spatially varying fusion priorities and limiting unnecessary modifications.
These observations are consistent with the improvements in GMSD-I, GMSD-O, and XRCS reported in Table~\ref{tab:quantitative_comparison}.

\subsubsection{Automatic and GPT Evaluation}

Table~\ref{tab:quantitative_comparison}(a) presents the quantitative comparison using automatic metrics.
XrayDoor achieves the best results on FID, GMSD-I, GMSD-O, and XRCS, demonstrating improved generation quality and region-aware consistency.
Interestingly, AnyDoor obtains higher CLIP-I, DINO-I, and DINO scores, suggesting stronger reference similarity but not necessarily more plausible X-ray composition.
These metrics primarily capture semantic or appearance similarity and do not explicitly evaluate background preservation or object-background interactions.
This distinction is further reflected in XRCS, where XrayDoor substantially outperforms AnyDoor (29.02 vs. 9.65), highlighting the importance of jointly considering reference-object consistency and background preservation.
Notably, lower reference similarity may arise from either plausible overlap-dependent appearance changes or undesired generation distortions, and should not be interpreted as evidence of improved composition alone.

Table~\ref{tab:quantitative_comparison}(b) reports the GPT-based evaluation.
XrayDoor achieves the highest Top-1 Ratio (50.44\%) and the lowest Average Rank (1.83), indicating the strongest overall preference among the compared methods.
It also obtains the best scores in Background Preservation, Overlap Rationality, and Object Fidelity, while matching the highest Perceptual Quality score.
These results complement the automatic metrics and further support the effectiveness of attenuation-inspired adaptive fusion in preserving object-background interactions.

\subsubsection{User Study}

We conduct a user study with 50 participants across 30 evaluation cases to assess human preferences for generated X-ray images.
As shown in Table~\ref{tab:quantitative_comparison}(c), XrayDoor achieves the highest Top-1 Ratio (54.40\%) and the lowest Average Rank (1.77), substantially outperforming competing methods.
These results further validate the perceptual benefits of imaging-aware reference editing.

We further examine the agreement between automatic metrics and human rankings using Spearman's rank correlation~\cite{spearman1961proof} and pairwise ranking agreement~\cite{kendall1938new}.
As reported in Table~\ref{tab:metric_human_agreement}, XRCS achieves a Spearman correlation of 0.744 and a pairwise agreement of 81.9\%, outperforming CLIP-I, DINO-I, DINO, and GMSD-I while remaining competitive with GMSD-O.
These findings support XRCS as a complementary metric for evaluating reference-object consistency and background preservation.
The questionnaire and evaluation protocol are provided in the supplementary material.

\begin{table}[t]
    \centering
    \scriptsize
    \setlength{\tabcolsep}{2pt}
    \renewcommand{\arraystretch}{0.8}
    \caption{Agreement with human preferences.}
    \label{tab:metric_human_agreement}
    \vspace{-5pt}

    \begin{tabular*}{\linewidth}{@{\extracolsep{\fill}}lcccccc@{}}
        \toprule
        Metric & CLIP-I & DINO-I & DINO & GMSD-I & GMSD-O & XRCS \\
        \midrule
        Mean $\rho$ $\uparrow$
        & 0.049 & 0.379 & 0.049 & 0.066 & 0.604
        & \textbf{0.744} \\
        Agreement(\%) $\uparrow$
        & 51.8 & 65.6 & 51.2 & 53.8 & 75.9
        & \textbf{81.9} \\
        \bottomrule
    \end{tabular*}

    \vspace{3pt}
    \parbox{\linewidth}{\scriptsize
        \textit{Notes.} $\rho$ denotes within-case Spearman
        correlation averaged over 30 cases. Agreement measures
        pairwise ordering consistency with human rankings.
    }
    \vspace{-5pt}
\end{table}

\begin{table}[t]
\centering

\scriptsize
\setlength{\tabcolsep}{11pt}
\renewcommand{\arraystretch}{0.8}
\caption{Comparison of different insertion layout generation strategies. 
}
\vspace{-10pt}
\begin{tabular}{@{}lcccc@{}}
\toprule
Method & ARE(\%)$\downarrow$ & CIR(\%)$\uparrow$ & VPR(\%)$\uparrow$ & PE$\uparrow$ \\
\midrule
RL + Rand. Size & 35.59 & 78.15 & 59.88 & 90.51 \\
RL + GT Size    & --    & 78.17 & 59.91 & \textbf{90.73} \\
BLM             & \textbf{31.64} & \textbf{88.20} & \textbf{72.56} & 87.39 \\
\bottomrule
\end{tabular}

\vspace{3pt}

\parbox{\linewidth}{\scriptsize
\textit{Notes.} All variants use the same AnyDoor baseline and differ only in the insertion-layout strategy. {RL and GT denote Random Location and Ground Truth. "--" indicates not applicable, as ground-truth sizes are directly provided. }}

\label{tab:blm_eval}
\vspace{-5pt}
\end{table}

\begin{table}[t]
\centering

\scriptsize
\renewcommand{\arraystretch}{0.8}
\setlength{\tabcolsep}{1pt} %

\caption{Effect of different insertion layout generation strategies.}
\vspace{-5pt}
\begin{tabular*}{\linewidth}{@{\extracolsep{\fill}}lccccccc@{}}
\toprule
Method &
FID$\downarrow$ &
C-I(\%)$\uparrow$ &
D-I(\%)$\uparrow$ &
DINO(\%)$\uparrow$ &
G-I$\downarrow$ &
G-O$\downarrow$ &
XRCS$\uparrow$ \\
\midrule

+ Rand.
& \textbf{2.98}
& \textbf{81.38}
& 62.89
& 47.05
& 33.48
& 33.46
& 8.02 \\

+ BLM
& 4.95
& 79.20
& 63.18
& 42.59
& \textbf{32.12}
& \textbf{32.33}
& 7.92 \\

+ BLM*
& 5.51
& 80.71
& \textbf{66.04}
& \textbf{47.37}
& 32.31
& 32.77
& \textbf{9.65} \\

\bottomrule
\end{tabular*}

\vspace{3pt}

\parbox{\linewidth}{\scriptsize
\textit{Notes.}
\textcolor{black}{+BLM jointly trains BLM with generation. +BLM* uses pretrained BLM during inference. }}

\label{tab:blm_ablation}
\vspace{-10pt}
\end{table}
\vspace{-1pt}
\subsection{Layout-aware Object Placement}
\vspace{-5pt}
The proposed BLM automatically predicts plausible object placement without manually specified editing regions. We evaluate BLM from two perspectives: layout rationality and its impact on the final image generation.

\subsubsection{Layout Rationality}

Table~\ref{tab:blm_eval} evaluates the effectiveness of BLM against two random-placement strategies.
BLM achieves the lowest Area Ratio Error (31.64\%) and the highest Container Inclusion Ratio (88.20\%) and Valid Placement Rate (72.56\%), demonstrating more accurate scale estimation and contextually plausible object placement.
Although its Position Entropy (87.39) is slightly lower than random placement, BLM substantially improves placement validity without severely restricting spatial diversity.
These results demonstrate the effectiveness of combining scene context and category-specific geometric priors for automatic insertion layout prediction.

\subsubsection{Effect on Image Generation}

Table~\ref{tab:blm_ablation} investigates the impact of different layout generation strategies on image synthesis.
Compared with random placement, jointly trained BLM improves GMSD-I and GMSD-O, while the pretrained BLM achieves higher DINO-I, DINO, and XRCS scores.
However, random placement yields the lowest FID, revealing a trade-off between distribution-level image quality and layout-aware generation.
Together with Table~\ref{tab:blm_eval}, these results suggest that improved layout rationality does not necessarily translate into consistent gains across conventional image quality metrics.
Additional comparisons of BLM training strategies are provided in the supplementary material.

\begin{table}[t]
    \centering
    \scriptsize
    \setlength{\tabcolsep}{1pt}
    \renewcommand{\arraystretch}{0.8}
    \caption{Effect of different attenuation-inspired diffusion guidance strategies.}
    \label{tab:mask_ablation}
    \vspace{-5pt}

    \begin{tabular*}{\linewidth}{@{\extracolsep{\fill}}lccccccc@{}}
        \toprule
        Method & FID$\downarrow$
        & C-I(\%)$\uparrow$ & D-I(\%)$\uparrow$
        & DINO(\%)$\uparrow$ & G-I$\downarrow$
        & G-O$\downarrow$ & XRCS$\uparrow$ \\
        \midrule
        AnyDoor
        & 4.67 & \textbf{79.95} & \textbf{67.76}
        & \textbf{46.83} & 31.74 & 31.82 & 9.94 \\
        + Hard Mask
        & 1.95 & 77.66 & 63.94
        & 36.70 & 31.86 & 24.15 & 21.21 \\
        + Soft Mask
        & \textbf{1.20} & 74.37 & 56.83
        & 23.96 & \textbf{25.65} & \textbf{18.88} & 12.75 \\
        + Soft Mask + TAF
        & 1.77 & 76.94 & 63.53
        & 36.78 & 30.59 & 23.87 & \textbf{27.61} \\
        \bottomrule
    \end{tabular*}

    \vspace{3pt}
    \parbox{\linewidth}{\scriptsize
        \textit{Notes.} +Hard/Soft Mask applies
        $M_{\mathrm{shape}}$/$M_{\mathrm{soft}}$ constraints.
        +TAF further introduces image-space supervision and
        adaptive fusion. All variants use manually specified layouts.
    }
    \vspace{-5pt}
\end{table}

\subsection{Attenuation-inspired Diffusion Guidance}

Table~\ref{tab:mask_ablation} investigates the contributions of different fusion-guidance strategies within PAF.
Introducing a hard mask improves XRCS from 9.94 to 21.21 by constraining the editing region, while replacing it with a soft priority map further improves FID and GMSD-I/O but reduces XRCS to 12.75.
This suggests that spatially adaptive latent guidance alone does not guarantee a balance between reference-object consistency and background preservation.
Incorporating Three-stage Adaptive Fusion (TAF) increases XRCS to 27.61, demonstrating the complementary role of image-space adaptive fusion in preserving object-background interactions.
Although the soft mask alone achieves the best FID and GMSD-I/O, the complete PAF provides the strongest region-aware consistency, highlighting the importance of combining latent-space priority guidance with image-space fusion.

\begin{table}[t]
\centering
\scriptsize
\setlength{\tabcolsep}{2pt}
\renewcommand{\arraystretch}{1.05}

\caption{Effect of different image generation strategies on downstream prohibited-item detection.}
\label{tab:downstream_detection}
\vspace{-5pt}
\begin{tabular*}{\columnwidth}{
    @{\extracolsep{\fill}}clccccc@{}
}
\toprule
& Training & AP(\%) & AP$_{75}$(\%) & Low & Medium & High \\
\midrule

& Real
& 75.97 & 82.92 & 84.69 & 79.25 & 69.39 \\
& +CopyPaste
& 76.48 & 84.25 & 84.48 & 79.53 & 70.42 \\
\raisebox{-0.5\height}[0pt][0pt]{%
    \rotatebox{90}{RetinaNet}}
& +AnyDoor~\cite{chen2024anydoor}
& 75.83 & 83.46 & 83.98 & 78.91 & 69.72 \\
& +Xsyn~\cite{sun2026taming}
& 75.87 & 83.42 & 84.10 & 79.05 & 69.66 \\
& +XrayDoor
& \textbf{76.80} & \textbf{84.41}
& \textbf{84.82} & \textbf{79.92} & \textbf{70.73} \\

\cmidrule(lr){1-7}

& Real
& 77.86 & 88.77 & 84.39 & 80.49 & 73.07 \\
& +CopyPaste
& 78.28 & 89.02 & 84.36 & 80.43 & 74.12 \\
\raisebox{-0.5\height}[0pt][0pt]{%
    \rotatebox{90}{Faster R-CNN}}
& +AnyDoor~\cite{chen2024anydoor}
& 77.82 & 88.73 & 84.22 & 79.88 & 73.37 \\
& +Xsyn~\cite{sun2026taming}
& 77.58 & 88.61 & 83.65 & 79.82 & 73.34 \\
& +XrayDoor
& \textbf{78.58} & \textbf{89.15}
& \textbf{84.70} & \textbf{80.84} & \textbf{74.27} \\

\cmidrule(lr){1-7}

& Real
& 79.15 & 87.18 & \textbf{85.99} & 82.05 & 73.94 \\
& +CopyPaste
& 79.15 & 87.35 & 85.70 & 81.56 & 74.38 \\
\raisebox{-0.5\height}[0pt][0pt]{%
    \rotatebox{90}{FCOS}}
& +AnyDoor~\cite{chen2024anydoor}
& 78.39 & 86.56 & 85.56 & 81.10 & 73.07 \\
& +Xsyn~\cite{sun2026taming}
& 78.60 & 86.85 & 85.27 & 81.14 & 73.78 \\
& +XrayDoor
& \textbf{79.47} & \textbf{87.67}
& 85.64 & \textbf{82.17} & \textbf{74.79} \\

\bottomrule
\end{tabular*}

\vspace{3pt}
\parbox{\columnwidth}{\scriptsize
\textit{Notes.} All detectors use ResNet-50 backbones. Values are means over three independent training runs, multiplied by 100. Low/Medium/High report AP(\%) on image-level bounding-box overlap groups containing 406/261/333 test images, respectively. Augmented settings add synthetic images equal to 50\% of the real training set. Bold indicates the highest mean within each detector. }
\vspace{-10pt}
\end{table}

\subsection{Downstream Object Detection}

To assess the practical utility of XrayDoor-generated images, we evaluate their impact on prohibited-item detection using RetinaNet~\cite{lin2017focal}, Faster R-CNN~\cite{ren2016faster}, and FCOS~\cite{tian2019fcos} on PIXray~\cite{ma2020automatic}.
As shown in Table~\ref{tab:downstream_detection}, XrayDoor achieves the highest overall AP and AP$_{75}$ across all three detectors, consistently outperforming alternative synthesis strategies.
Notably, the improvements are more pronounced in high-overlap scenarios, where XrayDoor increases AP by 1.34, 1.20, and 0.85 percentage points over real-only training for RetinaNet, Faster R-CNN, and FCOS, respectively.
These results suggest that imaging-aware reference editing is particularly beneficial for detection in cluttered X-ray scenes, where preserving object-background interactions is important.

\section{Limitations}

XrayDoor advances imaging-aware reference editing for X-ray security images but has two limitations.
First, its attenuation-inspired guidance relies on empirically supervised relative fusion priorities and RGB-space composition rather than calibrated X-ray imaging physics.
Second, the current framework focuses on single-object insertion and does not explicitly model complex multi-object interactions.
Extending XrayDoor toward more physically grounded composition and multi-object editing remains an important direction for future work.

\section{Conclusion}

We present XrayDoor, an imaging-aware reference editing framework that moves beyond conventional object replacement in X-ray security images.
By combining layout-aware object placement with attenuation-inspired diffusion guidance, XrayDoor enables automatic prohibited-item insertion while preserving object-background interactions.
We further establish an X-ray reference editing benchmark and introduce XRCS to jointly evaluate reference-object consistency and background preservation.
Extensive experiments demonstrate improved generation quality, more plausible overlap appearances, and consistent gains in downstream prohibited-item detection.
\section*{Acknowledgments}
This work was supported in part by the Beijing Key Laboratory of Multimodal Data Intelligent Perception and Governance.

{
    \small
    \bibliographystyle{ieeenat_fullname}
    \bibliography{main}

@String(ICCV= {Int. Conf. Comput. Vis.})

@String(AAAI = {AAAI})

@String(ICCV  = {ICCV})

@inproceedings{wei2020occluded,
  title={Occluded prohibited items detection: An x-ray security inspection benchmark and de-occlusion attention module},
  author={Wei, Yanlu and Tao, Renshuai and Wu, Zhangjie and Ma, Yuqing and Zhang, Libo and Liu, Xianglong},
  booktitle={Proceedings of the 28th ACM international conference on multimedia},
  pages={138--146},
  year={2020}
}

@inproceedings{ma2020automatic,
  title={Automatic annotation approach for prohibited item in X-ray image based on PANet},
  author={Ma, Bowen and Jia, Tong and Wu, Songsheng},
  booktitle={2020 10th Institute of Electrical and Electronics Engineers International Conference on Cyber Technology in Automation, Control, and Intelligent Systems (CYBER)},
  pages={130--133},
  year={2020},
  organization={IEEE}
}

@inproceedings{wang2021towards,
  title={Towards real-world prohibited item detection: A large-scale x-ray benchmark},
  author={Wang, Boying and Zhang, Libo and Wen, Longyin and Liu, Xianglong and Wu, Yanjun},
  booktitle={Proceedings of the IEEE/CVF international conference on computer vision},
  pages={5412--5421},
  year={2021}
}

@article{chen2024augmentation,
  title={Augmentation matters: a mix-paste method for X-ray prohibited item detection under noisy annotations},
  author={Chen, Ruikang and Yan, Yan and Xue, Jing-Hao and Lu, Yang and Wang, Hanzi},
  journal={IEEE Transactions on Information Forensics and Security},
  volume={20},
  pages={234--248},
  year={2024},
  publisher={IEEE}
}

@article{liu2024bgm,
  title={Bgm: Background mixup for x-ray prohibited items detection},
  author={Liu, Weizhe and Tao, Renshuai and Zhu, Hongguang and Sun, Yunda and Zhao, Yao and Wei, Yunchao},
  journal={arXiv preprint arXiv:2412.00460},
  year={2024}
}

@inproceedings{duan2023rwsc,
  title={Rwsc-fusion: Region-wise style-controlled fusion network for the prohibited x-ray security image synthesis},
  author={Duan, Luwen and Wu, Min and Mao, Lijian and Yin, Jun and Xiong, Jianping and Li, Xi},
  booktitle={Proceedings of the IEEE/CVF conference on computer vision and pattern recognition},
  pages={22398--22407},
  year={2023}
}

@inproceedings{chen2024anydoor,
  title={Anydoor: Zero-shot object-level image customization},
  author={Chen, Xi and Huang, Lianghua and Liu, Yu and Shen, Yujun and Zhao, Deli and Zhao, Hengshuang},
  booktitle={Proceedings of the IEEE/CVF conference on computer vision and pattern recognition},
  pages={6593--6602},
  year={2024}
}

@inproceedings{yang2023paint,
  title={Paint by example: Exemplar-based image editing with diffusion models},
  author={Yang, Binxin and Gu, Shuyang and Zhang, Bo and Zhang, Ting and Chen, Xuejin and Sun, Xiaoyan and Chen, Dong and Wen, Fang},
  booktitle={Proceedings of the IEEE/CVF conference on computer vision and pattern recognition},
  pages={18381--18391},
  year={2023}
}

@article{wang2024pad,
  title={PAD-F: Prior-Aware Debiasing Framework for Long-Tailed X-ray Prohibited Item Detection},
  author={Wang, Haoyu and Tao, Renshuai and Wang, Wei and Wei, Yunchao},
  journal={arXiv preprint arXiv:2411.18078},
  year={2024}
}

@article{yagoub2024enhancing,
  title={Enhancing X-ray Security Image Synthesis: Advanced Generative Models and Innovative Data Augmentation Techniques},
  author={Yagoub, Bilel and Kasem, Mahmoud SalahEldin and Kang, Hyun-Soo},
  journal={Applied Sciences},
  volume={14},
  number={10},
  pages={3961},
  year={2024},
  publisher={MDPI}
}

@article{wang2024delving,
  title={Delving into cluttered prohibited item detection for security inspection system},
  author={Wang, Hao and Jia, Tong and Ma, Bowen and Chen, Dongyue and Deng, Shizhuo},
  journal={IEEE Transactions on Industrial Informatics},
  volume={20},
  number={10},
  pages={11825--11834},
  year={2024},
  publisher={IEEE}
}

@inproceedings{tao2021towards,
  title={Towards real-world X-ray security inspection: A high-quality benchmark and lateral inhibition module for prohibited items detection},
  author={Tao, Renshuai and Wei, Yanlu and Jiang, Xiangjian and Li, Hainan and Qin, Haotong and Wang, Jiakai and Ma, Yuqing and Zhang, Libo and Liu, Xianglong},
  booktitle={Proceedings of the IEEE/CVF international conference on computer vision},
  pages={10923--10932},
  year={2021}
}

@article{park2011calculation,
  title={Calculation of effective atomic number and normal density using a source weighting method in a dual energy X-ray inspection system},
  author={Park, Ji Sung},
  journal={Journal of the Korean physical society},
  pages={2709--2713},
  year={2011}
}

@inproceedings{stauffer1999adaptive,
  title={Adaptive background mixture models for real-time tracking},
  author={Stauffer, Chris and Grimson, W Eric L},
  booktitle={Proceedings. 1999 IEEE computer society conference on computer vision and pattern recognition (Cat. No PR00149)},
  volume={2},
  pages={246--252},
  year={1999},
  organization={IEEE}
}

@inproceedings{caron2021emerging,
  title={Emerging properties in self-supervised vision transformers},
  author={Caron, Mathilde and Touvron, Hugo and Misra, Ishan and J{\'e}gou, Herv{\'e} and Mairal, Julien and Bojanowski, Piotr and Joulin, Armand},
  booktitle={Proceedings of the IEEE/CVF international conference on computer vision},
  pages={9650--9660},
  year={2021}
}

@article{xue2013gradient,
  title={Gradient magnitude similarity deviation: A highly efficient perceptual image quality index},
  author={Xue, Wufeng and Zhang, Lei and Mou, Xuanqin and Bovik, Alan C},
  journal={IEEE transactions on image processing},
  volume={23},
  number={2},
  pages={684--695},
  year={2013},
  publisher={IEEE}
}

@inproceedings{rombach2022high,
  title={High-resolution image synthesis with latent diffusion models},
  author={Rombach, Robin and Blattmann, Andreas and Lorenz, Dominik and Esser, Patrick and Ommer, Bj{\"o}rn},
  booktitle={Proceedings of the IEEE/CVF conference on computer vision and pattern recognition},
  pages={10684--10695},
  year={2022}
}

@article{yang2024dreammix,
  title={Dreammix: Decoupling object attributes for enhanced editability in customized image inpainting},
  author={Yang, Yicheng and Li, Pengxiang and Zhang, Lu and Ma, Liqian and Hu, Ping and Du, Siyu and Zhuge, Yunzhi and Jia, Xu and Lu, Huchuan},
  journal={arXiv preprint arXiv:2411.17223},
  year={2024}
}

@inproceedings{radford2021learning,
  title={Learning transferable visual models from natural language supervision},
  author={Radford, Alec and Kim, Jong Wook and Hallacy, Chris and Ramesh, Aditya and Goh, Gabriel and Agarwal, Sandhini and Sastry, Girish and Askell, Amanda and Mishkin, Pamela and Clark, Jack and others},
  booktitle={International conference on machine learning},
  pages={8748--8763},
  year={2021},
  organization={PmLR}
}

@inproceedings{huang2025dreamfuse,
  title={Dreamfuse: Adaptive image fusion with diffusion transformer},
  author={Huang, Junjia and Yan, Pengxiang and Liu, Jiyang and Wu, Jie and Wang, Zhao and Wang, Yitong and Lin, Liang and Li, Guanbin},
  booktitle={Proceedings of the IEEE/CVF International Conference on Computer Vision},
  pages={17292--17301},
  year={2025}
}

@article{gao2026evaluating,
  title={Evaluating image editing with LLMs: A comprehensive benchmark and intermediate-layer probing approach},
  author={Gao, Shiqi and Xu, Zitong and Fu, Kang and Duan, Huiyu and Min, Xiongkuo and Wang, Jia},
  journal={Displays},
  pages={103494},
  year={2026},
  publisher={Elsevier}
}

@inproceedings{porter1984compositing,
  title={Compositing digital images},
  author={Porter, Thomas and Duff, Tom},
  booktitle={Proceedings of the 11th annual conference on Computer graphics and interactive techniques},
  pages={253--259},
  year={1984}
}

@inproceedings{choi2021viton,
  title={Viton-hd: High-resolution virtual try-on via misalignment-aware normalization},
  author={Choi, Seunghwan and Park, Sunghyun and Lee, Minsoo and Choo, Jaegul},
  booktitle={Proceedings of the IEEE/CVF conference on computer vision and pattern recognition},
  pages={14131--14140},
  year={2021}
}

@article{li2019layoutgan,
  title={Layoutgan: Generating graphic layouts with wireframe discriminators},
  author={Li, Jianan and Yang, Jimei and Hertzmann, Aaron and Zhang, Jianming and Xu, Tingfa},
  journal={arXiv preprint arXiv:1901.06767},
  year={2019}
}

@inproceedings{gupta2021layouttransformer,
  title={Layouttransformer: Layout generation and completion with self-attention},
  author={Gupta, Kamal and Lazarow, Justin and Achille, Alessandro and Davis, Larry S and Mahadevan, Vijay and Shrivastava, Abhinav},
  booktitle={Proceedings of the IEEE/CVF International Conference on Computer Vision},
  pages={1004--1014},
  year={2021}
}

@inproceedings{sun2019image,
  title={Image synthesis from reconfigurable layout and style},
  author={Sun, Wei and Wu, Tianfu},
  booktitle={Proceedings of the IEEE/CVF International Conference on Computer Vision},
  pages={10531--10540},
  year={2019}
}

@article{hsieh2003computed,
  title={Computed tomography: principles, design, artifacts, and recent advances},
  author={Hsieh, Jiang},
  year={2003},
  publisher={SPIE press}
}

@inproceedings{xu2025lmm4edit,
  title={Lmm4edit: Benchmarking and evaluating multimodal image editing with lmms},
  author={Xu, Zitong and Duan, Huiyu and Liu, Bingnan and Ma, Guangji and Wang, Jiarui and Yang, Liu and Gao, Shiqi and Wang, Xiaoyu and Wang, Jia and Min, Xiongkuo and others},
  booktitle={Proceedings of the 33rd ACM International Conference on Multimedia},
  pages={6908--6917},
  year={2025}
}

@article{ma2024i2ebench,
  title={I2ebench: A comprehensive benchmark for instruction-based image editing},
  author={Ma, Yiwei and Ji, Jiayi and Ye, Ke and Lin, Weihuang and Wang, Zhibin and Zheng, Yonghan and Zhou, Qiang and Sun, Xiaoshuai and Ji, Rongrong},
  journal={Advances in Neural Information Processing Systems},
  volume={37},
  pages={41494--41516},
  year={2024}
}

@article{ren2016faster,
  title={Faster R-CNN: Towards real-time object detection with region proposal networks},
  author={Ren, Shaoqing and He, Kaiming and Girshick, Ross and Sun, Jian},
  journal={IEEE transactions on pattern analysis and machine intelligence},
  volume={39},
  number={6},
  pages={1137--1149},
  year={2016},
  publisher={IEEE}
}

@article{li2023blip,
  title={Blip-diffusion: Pre-trained subject representation for controllable text-to-image generation and editing},
  author={Li, Dongxu and Li, Junnan and Hoi, Steven},
  journal={Advances in Neural Information Processing Systems},
  volume={36},
  pages={30146--30166},
  year={2023}
}

@article{ye2023ip,
  title={Ip-adapter: Text compatible image prompt adapter for text-to-image diffusion models},
  author={Ye, Hu and Zhang, Jun and Liu, Sibo and Han, Xiao and Yang, Wei},
  journal={arXiv preprint arXiv:2308.06721},
  year={2023}
}

@inproceedings{li2023gligen,
  title={Gligen: Open-set grounded text-to-image generation},
  author={Li, Yuheng and Liu, Haotian and Wu, Qingyang and Mu, Fangzhou and Yang, Jianwei and Gao, Jianfeng and Li, Chunyuan and Lee, Yong Jae},
  booktitle={Proceedings of the IEEE/CVF conference on computer vision and pattern recognition},
  pages={22511--22521},
  year={2023}
}

@inproceedings{xie2023boxdiff,
  title={Boxdiff: Text-to-image synthesis with training-free box-constrained diffusion},
  author={Xie, Jinheng and Li, Yuexiang and Huang, Yawen and Liu, Haozhe and Zhang, Wentian and Zheng, Yefeng and Shou, Mike Zheng},
  booktitle={Proceedings of the IEEE/CVF international conference on computer vision},
  pages={7452--7461},
  year={2023}
}

@inproceedings{ruiz2023dreambooth,
  title={Dreambooth: Fine tuning text-to-image diffusion models for subject-driven generation},
  author={Ruiz, Nataniel and Li, Yuanzhen and Jampani, Varun and Pritch, Yael and Rubinstein, Michael and Aberman, Kfir},
  booktitle={Proceedings of the IEEE/CVF conference on computer vision and pattern recognition},
  pages={22500--22510},
  year={2023}
}

@inproceedings{lin2017focal,
  title={Focal loss for dense object detection},
  author={Lin, Tsung-Yi and Goyal, Priya and Girshick, Ross and He, Kaiming and Doll{\'a}r, Piotr},
  booktitle={Proceedings of the IEEE international conference on computer vision},
  pages={2980--2988},
  year={2017}
}

@article{mery2020x,
  title={X-ray baggage inspection with computer vision: A survey},
  author={Mery, Domingo and Saavedra, Daniel and Prasad, Mukesh},
  journal={Ieee Access},
  volume={8},
  pages={145620--145633},
  year={2020},
  publisher={IEEE}
}

@article{wang2024instantid,
  title={Instantid: Zero-shot identity-preserving generation in seconds},
  author={Wang, Qixun and Bai, Xu and Wang, Haofan and Qin, Zekui and Chen, Anthony and Li, Huaxia and Tang, Xu and Hu, Yao},
  journal={arXiv preprint arXiv:2401.07519},
  year={2024}
}

@article{batifol2025flux,
  title={Flux. 1 kontext: Flow matching for in-context image generation and editing in latent space},
  author={Batifol, Stephen and Blattmann, Andreas and Boesel, Frederic and Consul, Saksham and Diagne, Cyril and Dockhorn, Tim and English, Jack and English, Zion and Esser, Patrick and Kulal, Sumith and others},
  journal={arXiv e-prints},
  pages={arXiv--2506},
  year={2025}
}

@article{ho2020denoising,
  title={Denoising diffusion probabilistic models},
  author={Ho, Jonathan and Jain, Ajay and Abbeel, Pieter},
  journal={Advances in neural information processing systems},
  volume={33},
  pages={6840--6851},
  year={2020}
}

@inproceedings{jiang2026orionedit,
  title={OrionEdit: Bridging Reference and Source Images for Generalized Cross-Image Editing},
  author={Jiang, Zeyu and Po, Lai Man and Xu, Xuyuan and Wang, Yexin and Gong, Guoping and Wu, Haoxuan and Yan, Chenbo and Li, Kun and Liu, Yuyang},
  booktitle={Proceedings of the IEEE/CVF Conference on Computer Vision and Pattern Recognition},
  pages={9127--9138},
  year={2026}
}

@inproceedings{song2026insert,
  title={Insert anything: Image insertion via in-context editing in dit},
  author={Song, Wensong and Jiang, Hong and Yang, Zongxin and Cheng, Zheqiao and Quan, Ruijie and Yang, Yi},
  booktitle={Proceedings of the AAAI Conference on Artificial Intelligence},
  volume={40},
  number={11},
  pages={9097--9105},
  year={2026}
}

@inproceedings{wang2026i2i,
  title={I2i-bench: A comprehensive benchmark suite for image-to-image editing models},
  author={Wang, Juntong and Wang, Jiarui and Duan, Huiyu and Kang, Jiaxiang and Zhai, Guangtao and Min, Xiongkuo},
  booktitle={Proceedings of the IEEE/CVF Conference on Computer Vision and Pattern Recognition},
  pages={15354--15364},
  year={2026}
}

@article{cai2025conditional,
  title={Conditional diffusion models for X-ray security image synthesis: Addressing data scarcity in security inspection tasks},
  author={Cai, Da and Jia, Tong and Ma, Bowen and Wang, Hao and Li, Mingyuan and Chen, Dongyue},
  journal={Neurocomputing},
  pages={132231},
  year={2025},
  publisher={Elsevier}
}

@article{wang2026contextual,
  title={Contextual Style Coherence Network for X-Ray Prohibited Item Image Synthesis},
  author={Wang, Hao and Jia, Tong and Chen, Dongyue and Deng, Shizhuo},
  journal={IEEE Transactions on Image Processing},
  year={2026},
  publisher={IEEE}
}

@article{sun2026taming,
  title={Taming generative synthetic data for x-ray prohibited item detection},
  author={Sun, Jialong and Zhu, Hongguang and Liu, Weizhe and Sun, Yunda and Tao, Renshuai and Wei, Yunchao},
  journal={IEEE Transactions on Information Forensics and Security},
  year={2026},
  publisher={IEEE}
}

@article{spearman1961proof,
  title={The proof and measurement of association between two things.},
  author={Spearman, Charles},
  year={1961},
  publisher={Appleton-Century-Crofts}
}

@article{kendall1938new,
  title={A new measure of rank correlation},
  author={Kendall, Maurice G and others},
  journal={Biometrika},
  volume={30},
  number={1-2},
  pages={81--93},
  year={1938},
  publisher={Oxford University Press}
}

@inproceedings{tian2019fcos,
  title={Fcos: Fully convolutional one-stage object detection},
  author={Tian, Zhi and Shen, Chunhua and Chen, Hao and He, Tong},
  booktitle={2019 IEEE/CVF international conference on computer vision (ICCV)},
  pages={9626--9635},
  year={2019},
  organization={Ieee}
}

@article{wang2004image,
  title={Image quality assessment: from error visibility to structural similarity},
  author={Wang, Zhou and Bovik, Alan C and Sheikh, Hamid R and Simoncelli, Eero P},
  journal={IEEE transactions on image processing},
  volume={13},
  number={4},
  pages={600--612},
  year={2004},
  publisher={IEEE}
}

@article{oquab2023dinov2,
  title={Dinov2: Learning robust visual features without supervision},
  author={Oquab, Maxime and Darcet, Timoth{\'e}e and Moutakanni, Th{\'e}o and Vo, Huy and Szafraniec, Marc and Khalidov, Vasil and Fernandez, Pierre and Haziza, Daniel and Massa, Francisco and El-Nouby, Alaaeldin and others},
  journal={arXiv preprint arXiv:2304.07193},
  year={2023}
}

@article{kynkaanniemi2022role,
  title={The role of imagenet classes in fr$\backslash$'echet inception distance},
  author={Kynk{\"a}{\"a}nniemi, Tuomas and Karras, Tero and Aittala, Miika and Aila, Timo and Lehtinen, Jaakko},
  journal={arXiv preprint arXiv:2203.06026},
  year={2022}
}

@article{loshchilov2017decoupled,
  title={Decoupled weight decay regularization},
  author={Loshchilov, Ilya},
  journal={arXiv preprint arXiv:1711.05101},
  year={2017}
}

@article{jocher2022ultralytics,
  title={ultralytics/yolov5: v7. 0-yolov5 sota realtime instance segmentation},
  author={Jocher, Glenn and Chaurasia, Ayush and Stoken, Alex and Borovec, Jirka and Kwon, Yonghye and Michael, Kalen and Fang, Jiacong and Yifu, Zeng and Wong, Colin and Montes, Diego and others},
  journal={Zenodo},
  year={2022}
}

@inproceedings{girshick2015fast,
  title={Fast r-cnn},
  author={Girshick, Ross},
  booktitle={Proceedings of the IEEE international conference on computer vision},
  pages={1440--1448},
  year={2015}
}

@article{rezatofighi2019generalized,
  title={Generalized intersection over union: A metric and a loss for bounding box regression},
  author={Rezatofighi, Hamid and Tsoi, Nathan and Gwak, JunYoung and Sadeghian, Amir and Reid, Ian and Savarese, Silvio},
  journal={arXiv preprint arXiv:1902.09630},
  year={2019}
}

@article{shannon1948mathematical,
  title={A mathematical theory of communication},
  author={Shannon, Claude Elwood},
  journal={The Bell system technical journal},
  volume={27},
  number={3},
  pages={379--423},
  year={1948},
  publisher={Nokia Bell Labs}
}

@inproceedings{liu2026mix,
  title={MIX-based Foreground and Background Patch Augmentation Guided by Physics and Material Properties for X-ray Detection},
  author={Liu, Xintong and Chang, Dongliang and Tong, Yujun and Ma, Zhanyu},
  booktitle={2026 IEEE/CVF Winter Conference on Applications of Computer Vision (WACV)},
  pages={977--987},
  year={2026},
  organization={IEEE}
}

@inproceedings{zhang2025hsv,
  title={HSV-RGB BI-Modal Feature Fusion for Prohibited Item Detection in X-Ray Images},
  author={Zhang, Naixin and Chang, Dongliang and Yang, Yuqi and Sui, Yunfeng and Wang, Ruiping and Ma, Zhanyu},
  booktitle={2025 9th IEEE International Conference on Network Intelligence and Digital Content (IC-NIDC)},
  pages={243--247},
  year={2025},
  organization={IEEE}
}

@inproceedings{yang2026recolour,
  title={Recolour What Matters: Region-Aware Colour Editing via Token-Level Diffusion},
  author={Yang, Yuqi and Chang, Dongliang and Ling, Yijia and Du, Ruoyi and Ma, Zhanyu},
  booktitle={European Conference on Computer Vision},
  pages={609--627},
  year={2026},
  organization={Springer}
}
}
\newpage
\maketitlesupplementary
\section{X-ray Imaging Background}

\subsection{X-ray Imaging Principles and Material Characteristics}

X-ray security images are generated based on dual-energy X-ray imaging technology, where different materials exhibit different attenuation characteristics. Unlike natural images, object appearance in X-ray images is determined by material properties and X-ray attenuation rather than only depth ordering.

Following previous studies~\cite{park2011calculation}, the attenuation ratio between low-energy and high-energy X-rays can be formulated as:
\begin{equation}
R=
\frac{\ln(I_0^{low}/I^{low})}
{\ln(I_0^{high}/I^{high})}
=
\frac{\mu^{\mathrm{low}}d}
{\mu^{\mathrm{high}}d}
\propto
\frac{\mu^{\mathrm{low}}}
{\mu^{\mathrm{high}}},
\end{equation}
where $I_0$ and $I$ denote the incident and detected X-ray intensity, $\mu$ represents the linear attenuation coefficient, and $d$ denotes the propagation distance. The simplified X-ray attenuation process follows the Beer-Lambert law~\cite{hsieh2003computed}:
\begin{equation}
I=I_0e^{-\mu d}.
\end{equation}

According to effective atomic numbers, materials in X-ray security images are generally categorized into three types: organic materials, mixed materials, and inorganic materials. These materials are displayed in orange, green, and blue, respectively.

\begin{figure}[t]
    \centering
    \includegraphics[width=\linewidth]{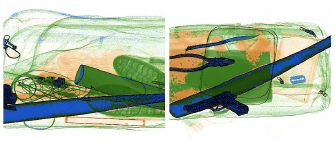}
    \caption{
    Representative pseudo-color overlap appearances in X-ray security images~\cite{ma2020automatic}.
    }
    \label{fig:X-ray Images from the PIXray Dataset}
\end{figure}

Prior studies and empirical observations report recurring material-dependent pseudo-color and overlap patterns in X-ray security images. Based on these observations, we assign attenuation-related relative fusion priorities using empirical rules: regions rendered in blue receive higher priority than those rendered in green, followed by those rendered in orange. Overlaps between regions with similar material appearances are expected to appear darker, as shown in Figure~\ref{fig:X-ray Images from the PIXray Dataset}. These rules are used to construct pseudo labels and evaluation guidance. They represent qualitative image-space heuristics rather than calibrated material ordering or quantitative attenuation relationships.

\subsection{Statistics of Public X-ray Security Inspection Datasets}

Existing X-ray security inspection image datasets \cite{wei2020occluded,ma2020automatic,wang2021towards} exhibit limited
category coverage and varying degrees of category imbalance. As shown in the Table~\ref{tab:dataset_statistics}, the ratio between the largest and smallest category numbers in the PIDray dataset reaches 3.43, exhibiting a significant long-tail distribution characteristic. In addition, OPIXray only contains five categories of knives. Compared with the diverse categories of prohibited items encountered in real-world security inspection scenarios, its category diversity and dataset scale are both significantly insufficient.

\begin{table}[t]
\centering

\vspace{-6pt}

\scriptsize
\setlength{\tabcolsep}{25pt}
\renewcommand{\arraystretch}{0.8}
\caption{Material categories and corresponding color representations in dual-energy X-ray imaging.~\cite{tao2021towards}}
\vspace{-5pt}
\begin{tabular}{@{}lcc@{}}
\toprule
Material Type & Common Elements & Color \\
\midrule

Organic Materials
& C/H/O/N
& Orange
\\

Mixed Materials
& Al/NaCl
& Green
\\

Inorganic Materials
& Fe/Cu/Pb
& Blue
\\

\bottomrule
\end{tabular}

\label{tab:material_color}
\vspace{-10pt}

\end{table}

\begin{table}[t]
\centering

\vspace{-6pt}

\scriptsize
\setlength{\tabcolsep}{6pt}
\renewcommand{\arraystretch}{0.85}
\caption{Statistics and category imbalance analysis of commonly used X-ray security inspection datasets.}
\vspace{-5pt}
\begin{tabular}{@{}lccccc@{}}
\toprule
Dataset & Img. & Cat. & Max. & Min. & IR \\
\midrule

OPIXray~\cite{wei2020occluded}
& 8,885
& 5
& 2,040
& 1,044
& 1.95$\times$
\\

PIXray~\cite{ma2020automatic}
& 5046
& 15
& 1,066
& 832
& 1.28$\times$
\\

PIDray~\cite{wang2021towards}
& 124,486$^{*}$
& 12
& 7,779
& 2,271
& 3.43$\times$
\\

\bottomrule
\end{tabular}

\vspace{3pt}

\parbox{\linewidth}{\scriptsize
\textit{Notes.}
Img. and Cat. denote the numbers of images and categories. Max. and Min. denote the maximum and minimum numbers of images containing a category, respectively. Multiple instances of the same category in one image are counted once. IR is Max./Min.
$^{*}$ indicates that not all images contain prohibited items.
}

\label{tab:dataset_statistics}
\vspace{-10pt}

\end{table}

\section{Dataset Construction}
\subsection{Training Dataset}

Following the construction strategy of the VitonHD dataset~\cite{choi2021viton}, we construct a dataset for X-ray security image generation based on the PIXray dataset~\cite{ma2020automatic}. The dataset consists of a training set and a test set, which share a similar structure. Both sets contain single-object reference images of prohibited items, binary masks aligned with the reference prohibited item image, original X-ray security images containing prohibited items, and corresponding background masks. In addition, each sample records the category information of the prohibited item to be inserted in the corresponding image. All background images and their corresponding masks are resized to a unified spatial resolution.

\subsection{Benchmark}

Following the approach of DreamMix\cite{yang2024dreammix}, we construct a benchmark test set for X-ray security image generation tasks. The benchmark is built upon the PIXray dataset\cite{ma2020automatic}, covering 15 categories of prohibited items, where 5 representative reference prohibited item images are selected for each category. We categorize background complexity into three levels: simple, medium, and complex, and select a total of 100 images from the test split as backgrounds. For each object category, we compute the mean maximum side length, $\max(h,w)$, from the dataset annotations and use it to construct additional manually specified insertion layouts for settings where automatic layout prediction is unavailable. Finally, we construct a total of 7,500 editing pairs consisting of a background image, an editing mask, and a reference prohibited item image. All background images are processed with standardized padding and center cropping, and uniformly resized to a resolution of $512\times512$.

\section{Training and Implementation Details}

\subsection{Hyperparameter Settings}

Based on the analysis in Sec.~\ref{sec:training_strategy}, we train the image generation model and BLM separately. The image generation model adopts Stable Diffusion v2.1\cite{rombach2022high} as the backbone generator. Following the baseline AnyDoor settings~\cite{chen2024anydoor}, given the background image and the bounding box condition, the bounding box is first expanded into a square region with a side length twice that of the original bounding box. The cropped square region is then resized to $512\times512$ as the input of the diffusion model. During training, the AdamW optimizer\cite{loshchilov2017decoupled} is employed with an initial learning rate of $1\times10^{-5}$. Based on the qualitative comparison in Sec.~\ref{sec:sampling_steps}, we use 46 sampling steps by default to preserve structural details while limiting over-editing. Other baseline methods are implemented using their officially recommended inference configurations. Unless otherwise stated, diffusion generation experiments use a single run with seed 42. Downstream detector results are averaged over three independent training runs.

For BLM training, we adopt a lightweight YOLOv5-style detector\cite{jocher2022ultralytics} as the backbone layout predictor. Background images are resized to $512\times512$, while the category-specific GMM statistics provide geometric-prior features for BLM. The AdamW optimizer\cite{loshchilov2017decoupled} is used with an initial learning rate of $1\times10^{-4}$. In the main experiments, the thresholds of the Three-stage Adaptive Fusion (TAF) strategy are fixed at $t_l=0.4$ and $t_h=0.6$.

\subsection{Loss Functions and Optimization Objectives}

\subsubsection{BLM Loss}

BLM uses a lightweight YOLOv5-style
predictor~\cite{jocher2022ultralytics} and is trained independently with four loss terms: binary cross-entropy for objectness $L_{\mathrm{obj}}$, Smooth L1 bounding-box regression $L_{\mathrm{bbox}}$~\cite{girshick2015fast}, GIoU loss $L_{\mathrm{giou}}$~\cite{rezatofighi2019generalized}, and classification cross-entropy $L_{\mathrm{cls}}$. The overall objective is
\begin{equation}
L_{\mathrm{BLM}}
=
\lambda_{\mathrm{obj}}L_{\mathrm{obj}}
+
\lambda_{\mathrm{bbox}}L_{\mathrm{bbox}}
+
\lambda_{\mathrm{giou}}L_{\mathrm{giou}}
+
\lambda_{\mathrm{cls}}L_{\mathrm{cls}},
\end{equation}
where all loss weights are set to 1.0. Although the four terms use identical weights, their actual contribution may differ due to different numerical scales and sample distributions.

\subsubsection{PMM Loss}

The Priority Mapping Module (PMM) is trained separately using rule-derived pseudo labels constructed from X-ray pseudo-color characteristics and empirical observations. Sampled pixels receive material-category labels based on RGB-ratio, brightness, and saturation rules, while category-dependent intervals and brightness mappings provide continuous relative-priority labels.

The training objective combines the material-category classification loss $L_{\mathrm{mat}}$ and the relative-priority regression loss $L_{\tau}$:

\begin{equation}
L_{\mathrm{PMM}}
=
\lambda_{\mathrm{mat}}L_{\mathrm{mat}}
+
\lambda_{\tau}L_{\tau},
\end{equation}
where $L_{\mathrm{mat}}$ supervises the rule-derived categories and $L_{\tau}$ regresses relative fusion priorities. We use $\lambda_{\mathrm{mat}}=1.0$ and $\lambda_{\tau}=1000$ to balance the loss scales. The priority $\tau$ is an attenuation-related relative priority rather than a calibrated physical attenuation coefficient, and its quantitative correspondence to physical attenuation has not been validated.

\subsubsection{Diffusion Loss}

The diffusion model is optimized using the original diffusion training
loss, color consistency loss, and variational lower bound (VLB) loss. The total diffusion training objective is:
\begin{equation}
L_{\mathrm{diffusion}}
=
\lambda_{\mathrm{simple}}L_{\mathrm{simple}}
+
\lambda_{\mathrm{color}}L_{\mathrm{color}}
+
\lambda_{\mathrm{vlb}}L_{\mathrm{vlb}}, 
\end{equation}
we follow the default loss configuration of AnyDoor~\cite{chen2024anydoor} and set $\lambda_{\mathrm{simple}}=1.0$ and $\lambda_{\mathrm{vlb}}=0.0$. We additionally set $\lambda_{\mathrm{color}}=0.05$ for fusion-guided color consistency. Accordingly, the VLB term is retained in the general formulation but is not activated in the current implementation.

\section{Evaluation Metrics and Protocols}
\subsection{General Image Quality Metrics}
For the quantitative evaluation of image generation capability, we first adopt commonly used evaluation metrics in the general image editing field, including FID\cite{kynkaanniemi2022role}, CLIP-I\cite{radford2021learning}, DINO-I, DINO\cite{oquab2023dinov2}, GMSD-I, and GMSD-O\cite{xue2013gradient}. Following~\cite{kynkaanniemi2022role}, FID uses the CLIP model as the feature extractor~\cite{radford2021learning} and measures the distribution distance between the generated images and the PIXray test set to evaluate the overall realism of the generated images. CLIP-I extracts visual features through the CLIP visual encoder and calculates the cosine similarity between the generated objects and the reference prohibited item image to evaluate their semantic consistency. DINO-I and DINO extract features based on DINOv2 and similarly calculate the feature similarity between the generated objects and reference prohibited item images, focusing on evaluating the preservation of fine-grained object details. DINO-I applies soft-mask-based background subtraction and object cropping before computing feature similarity to the reference object. GMSD-I and GMSD-O compare the generated image with the original background. We first crop both images to the bounding box of $M_{\mathrm{soft}}>0.05$, then compute the standard deviation of gradient-magnitude similarity inside and outside the aligned object shape mask, respectively. Both values are multiplied by 100, with lower values indicating better gradient consistency with the background.

\subsection{X-ray Region-aware Consistency Score (XRCS)}

Existing image editing metrics mainly assess reference-object similarity or global image quality, but do not jointly measure object-similarity gain over the unchanged background and background preservation. We therefore introduce the \textbf{X-ray Region-aware Consistency Score (XRCS)} to evaluate these two complementary objectives over input-defined regions. XRCS is a task-specific metric for assessing visual consistency in X-ray security images rather than a calibrated measure of material attenuation or physical correctness.

\paragraph{Inputs and alignment.} Let $I$, $I_{\mathrm{bg}}$, and $I_{\mathrm{tg}}^{\mathrm{align}}$ denote the generated
image, original background image, and aligned reference-object canvas, respectively. Let $M_{\mathrm{soft}}\in[0,1]$ denote the final overlap-priority map defined in Eq.~(12) of the main paper, and let $M_{\mathrm{shape}}\in\{0,1\}$ denote the reference-object shape mask aligned to the insertion layout. For all methods, the same frozen PMM computes $M_{\mathrm{soft}}$ from the reference object and original background under the specified layout, independently of the generated image. $I_{\mathrm{tg}}^{\mathrm{align}}$ is obtained by cropping $I_{\mathrm{tg}}$ using its shape mask, resizing the cropped object to the bounding box of $M_{\mathrm{soft}}>0.05$, and placing it on a zero-filled canvas. Specifically, we define object, internal-background, and external-background weights as
\begin{equation}
\begin{aligned}
W_{\mathrm{obj}}
&=M_{\mathrm{shape}}\odot M_{\mathrm{soft}},\\
W_{\mathrm{in}}
&=M_{\mathrm{shape}}\odot
  (1-M_{\mathrm{soft}})
  \odot\mathbbm{1}
  [M_{\mathrm{soft}}<t_{\mathrm{eval}}],\\
W_{\mathrm{out}}
&=1-M_{\mathrm{shape}}.
\end{aligned}
\label{eq:xrcs_weights}
\end{equation}
where $\mathbbm{1}[\cdot]$ denotes the indicator function and $t_{\mathrm{eval}}=0.3$ is fixed for all evaluations. The evaluation threshold is independent of the TAF generation thresholds $t_l$ and $t_h$ defined in Eq.~(14) of the main paper.

\paragraph{Local RGB similarity.} For each RGB channel $c$, we use SSIM~\cite{wang2004image} as the local structural similarity primitive 
\begin{equation}
Q_c(X,Y)=
\frac{
(2\mu_{X,c}\mu_{Y,c}+C_1)
(2\sigma_{XY,c}+C_2)}
{
(\mu_{X,c}^{2}+\mu_{Y,c}^{2}+C_1)
(\sigma_{X,c}^{2}+\sigma_{Y,c}^{2}+C_2)}.
\label{eq:xrcs_ssim}
\end{equation}
where $\mu$, $\sigma^2$, and $\sigma_{XY}$ denote local means, variances, and covariance, respectively, computed using an $11\times11$ Gaussian window with standard deviation $1.5$, population normalization, and reflect padding. For RGB values in $[0,255]$, $C_1=(0.01\times 255)^2$ and $C_2=(0.03\times 255)^2$. We average the three channel maps:
\begin{equation}
Q(X,Y)=\frac{1}{3}\sum_{c=1}^{3}Q_c(X,Y).
\end{equation}
For a nonempty weight map $W$, regional similarity is
\begin{equation}
q_W(X,Y)=
\operatorname{clip}_{[0,1]}
\left(
\frac{\sum_p W(p)Q(X,Y)(p)}
     {\sum_p W(p)}
\right),
\label{eq:xrcs_pool}
\end{equation}
where $\operatorname{clip}_{[0,1]}(\cdot)$ clips the
regionally averaged similarity to $[0,1]$.

\paragraph{Background-referenced object-similarity gain.}
We compute the similarities of the generated image and original background to the aligned reference object:
\begin{equation}
\begin{aligned}
q_{\mathrm{gen}}
&=
q_{W_{\mathrm{obj}}}
\left(
I,I_{\mathrm{tg}}^{\mathrm{align}}
\right),\\
q_{\mathrm{base}}
&=
q_{W_{\mathrm{obj}}}
\left(
I_{\mathrm{bg}},
I_{\mathrm{tg}}^{\mathrm{align}}
\right).
\end{aligned}
\label{eq:xrcs_object_similarity}
\end{equation}
The object score is the normalized similarity gain over leaving the original background unchanged without insertion:
\begin{equation}
S_{\mathrm{obj}}
=
\operatorname{clip}_{[0,1]}
\left(
\frac{
q_{\mathrm{gen}}-q_{\mathrm{base}}
}{
1-q_{\mathrm{base}}+\epsilon
}
\right),
\label{eq:xrcs_object_gain}
\end{equation}
where $\epsilon=10^{-8}$ and $S_{\mathrm{obj}}=0$ when $q_{\mathrm{gen}}\leq q_{\mathrm{base}}$.

\paragraph{Background preservation and aggregation.}
We compute background similarities inside and outside
the object shape:
\begin{equation}
S_{\mathrm{in}}
=
q_{W_{\mathrm{in}}}
\left(I,I_{\mathrm{bg}}\right),
\qquad
S_{\mathrm{out}}
=
q_{W_{\mathrm{out}}}
\left(I,I_{\mathrm{bg}}\right),
\label{eq:xrcs_background_similarity}
\end{equation}
then we leverage the harmonic mean with a numerical stability term
\begin{equation}
H(a,b)=\frac{2ab}{a+b+\epsilon}
\end{equation}
to calculate the overall background score as
\begin{equation}
S_{\mathrm{bg}}=
\begin{cases}
H(S_{\mathrm{in}},S_{\mathrm{out}}),
& \sum_p W_{\mathrm{in}}(p)>\epsilon,\\
S_{\mathrm{out}}, & \text{otherwise}.
\end{cases}
\end{equation}

The final score for each image is:
\begin{equation}
\mathrm{XRCS}
=
100\,H
\left(
S_{\mathrm{obj}},
S_{\mathrm{bg}}
\right).
\label{eq:xrcs_final}
\end{equation}

Inputs with empty $W_{\mathrm{obj}}$ or $W_{\mathrm{out}}$ support, or $q_{\mathrm{base}}\geq1-10^{-6}$, are excluded. XRCS ranges from 0 to 100 and is averaged over valid per-image scores. Evaluation masks depend only on the inputs and insertion layout and are shared across methods using the same layout. XRCS assesses visual consistency without validating physical correctness.

\subsection{Layout Rationality Metrics}
The objective of BLM is to predict plausible insertion layouts, including object locations and category-appropriate sizes. Since multiple valid layouts may exist for a given background image, conventional object detection metrics are insufficient to evaluate layout prediction quality. Therefore, we evaluate BLM from the perspective of layout rationality rather than detection accuracy. Following previous studies on layout generation and spatial relationship modeling~\cite{li2019layoutgan,gupta2021layouttransformer,sun2019image}, we evaluate layout rationality from two aspects: location rationality and size rationality.

For location rationality, we adopt four metrics: Container Inclusion Ratio (CIR), Valid Placement Rate (VPR), Area Ratio Error(ARE), and Position Entropy (PE). Specifically, let $B_i$, $B_i^{\mathrm{gt}}$, and $M_i^{\mathrm{container}}$ denote the $i$-th predicted box, reference box, and binary luggage-region mask, respectivel

\paragraph{Container Inclusion Ratio (CIR).}
CIR measures the proportion of the predicted region inside the luggage region. We clip $B_i$ to the image boundaries and rasterize it into $M_i^{pred}$. The dataset-level score is
\begin{equation}
\mathrm{CIR}=
\frac{1}{N}\sum_{i=1}^{N}
\frac{
\operatorname{Area}\!\left(
M_i^{\mathrm{pred}}\cap M_i^{\mathrm{container}}
\right)}
{\operatorname{Area}\!\left(M_i^{\mathrm{pred}}\right)},
\end{equation}
where $\operatorname{Area}(\cdot)$ denotes the area covered
by a binary mask.

\paragraph{Valid Placement Rate (VPR).}
VPR measures the fraction of placements satisfying both center-inclusion and region-coverage constraints:
\begin{equation}
\mathrm{VPR}=\frac{1}{N}\sum_{i=1}^{N}
\mathbbm{}{1}\!\left[M_i^{\mathrm{container}}(c_i)>0\right]
\mathbbm{1}\!\left[\mathrm{CIR}_i\geq\tau_{\mathrm{CIR}}\right],
\end{equation}
where $c_i$ is the center of the clipped predicted box, $\mathbbm{1}[\cdot]$ denotes the indicator function, and $\tau_{\mathrm{CIR}}=0.8$ requires at least 80\% of the predicted region to lie within the luggage region.

\paragraph{Area Ratio Error (ARE).}
ARE measures the relative area difference between predicted and ground-truth boxes:
\begin{equation}
\mathrm{ARE}=
\frac{1}{|\mathcal{V}|}\sum_{i\in\mathcal{V}}
\frac{
\left|A_{\square}(B_i)-A_{\square}(B_i^{\mathrm{gt}})\right|
}{
A_{\square}(B_i^{\mathrm{gt}})
},
\end{equation}
where $\mathcal{V}$ contains samples with valid boxes and $A_{\square}(B)=\max(w,h)^2$.

\paragraph{Position Entropy (PE).}
PE measures layout diversity using normalized Shannon entropy~\cite{shannon1948mathematical} over a $10\times10$ grid of normalized predicted box centers.

\begin{figure*}
    \centering
    \includegraphics[width=\linewidth]{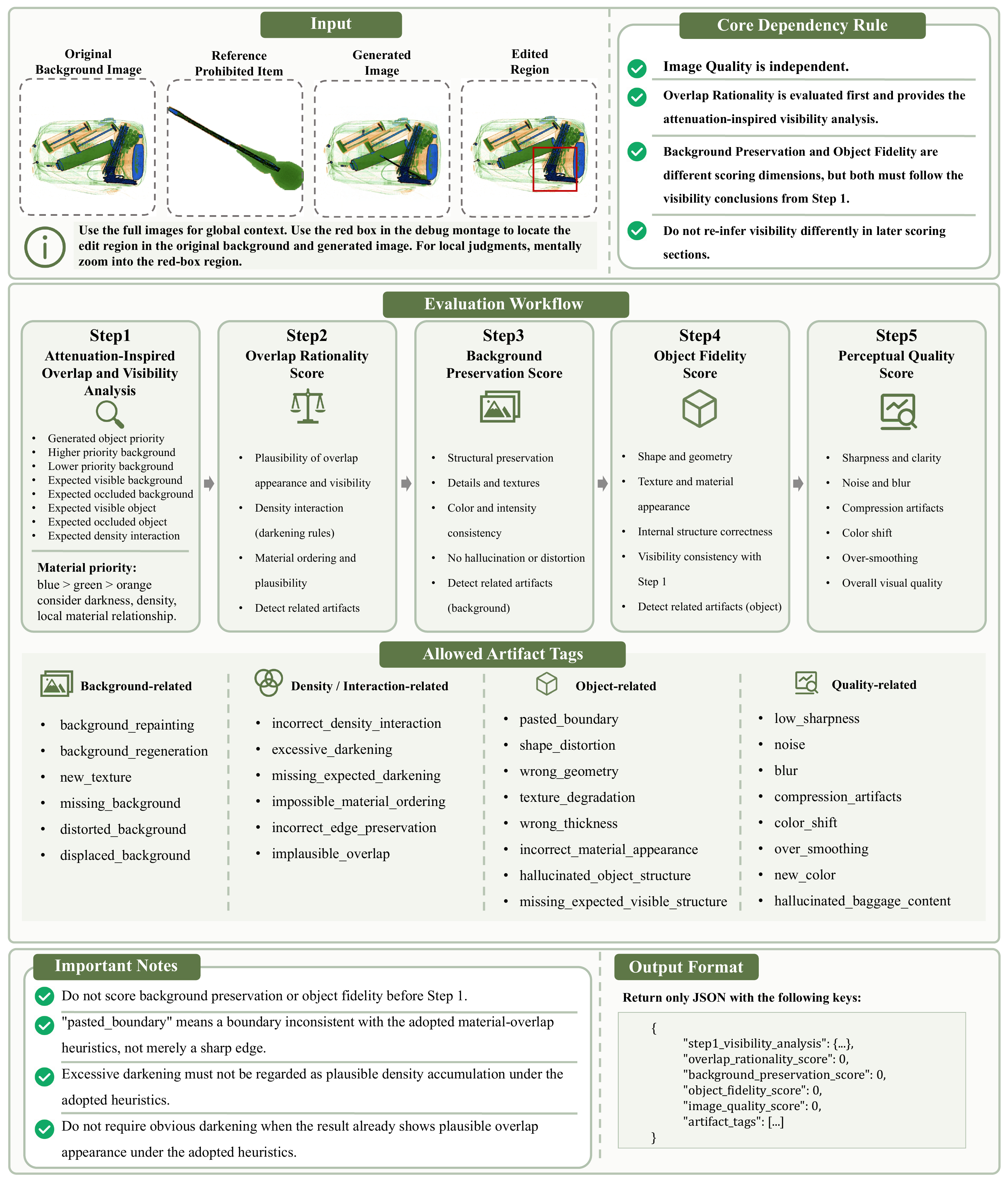}
    \caption{Overview of the GPT evaluation protocol. The figure illustrates the input configuration, hierarchical evaluation workflow, artifact categories, and structured output format. The material-ordering and darkening criteria are empirical attenuation-inspired heuristics and do not constitute validation of physical correctness.}
    \label{fig:prompt}
\end{figure*}
\section{GPT Evaluation Protocol}
Inspired by recent GPT-based image editing evaluation frameworks~\cite{gao2026evaluating,xu2025lmm4edit,ma2024i2ebench}, we design a GPT evaluation protocol tailored for X-ray security image generation to assess the quality of generated results. Fig.~\ref{fig:prompt} illustrates the input prompt design and the corresponding input-output examples used for GPT evaluation. For each of the 15 prohibited-item categories, we randomly sample five aligned test cases. For each case, the generated results of five methods are evaluated independently, resulting in 75 evaluated images per method and 375 method-specific evaluations in total. Each generated image is evaluated through one GPT inference. The evaluation takes four images as input: the original background image, the reference prohibited item image, the generated image, and the background image with the annotated editing region. The annotated image provides spatial guidance to help the model focus on the edited region and assess the generated overlap appearance according to the attenuation-inspired heuristics specified in the prompt.

Each generated sample is evaluated from four dimensions, with scores ranging from 1 to 5:
\begin{itemize}
    \item \textbf{Overlap Rationality:} 
    Evaluates the plausibility of object-background overlap, including visibility, relative material ordering, and overlap-induced darkening, according to the attenuation-inspired heuristics in Step~1.
    \item \textbf{Background Preservation:} Evaluates the preservation of background structures expected to remain visible according to Step~1, both within and outside the edited region. Unnecessary changes, distortions, and background artifacts reduce the score.
    \item \textbf{Object Fidelity}: 
    Evaluates the consistency of the visible portions of the generated prohibited item with the reference object, following the visibility conclusions from Step~1. It considers object shape, geometry, internal structure, texture details, and material appearance.
    \item \textbf{Perceptual Quality}: 
    Evaluates the overall visual quality of the generated X-ray image by considering factors such as sharpness, structural clarity, noise, blur, artifacts, and overall visual plausibility as an X-ray security image.
\end{itemize}
For each test case, we average the Perceptual Quality (PQ), Background Preservation (BP), Overlap Rationality (OR), and Object Fidelity (OF) scores to obtain an overall GPT score. The five methods are ranked accordingly, from which Top-1 Ratio (T1R) and Average Rank (AvgR) are calculated across all test cases. For ties, average ranks are assigned and the Top-1 credit is divided equally among the tied methods.

During evaluation, the overlap relationship is analyzed first, followed by independent assessment of the four dimensions. This evaluation order is intended to reduce the possibility of treating plausible overlap-dependent visibility changes as background corruption or object structure degradation. All GPT evaluations are conducted using GPT-5.5.

Table~\ref{tab:gpt_score_distribution} reports the mean and standard deviation of GPT scores across evaluated samples. XrayDoor obtains the highest mean BP, OR, and OF scores, and ties with DreamFuse on PQ. These results indicate favorable appearance-based assessment under the specified prompt, rather than validation of physical correctness. The standard deviations describe score variation across samples, not training stability.

\begin{table}[t]
\centering
\vspace{-6pt}

\scriptsize
\setlength{\tabcolsep}{2pt}
\renewcommand{\arraystretch}{0.8}
\caption{GPT evaluation score distribution (Mean $\pm$ Std).}
\label{tab:gpt_score_distribution}
\vspace{-5pt}

\begin{tabular*}{\linewidth}{@{\extracolsep{\fill}}lcccc@{}}
\toprule
Method & PQ & BP & OR & OF \\
\midrule

DreamFuse~\cite{huang2025dreamfuse}
& 4.63 $\pm$ 0.49
& 3.69 $\pm$ 0.77
& 3.23 $\pm$ 0.91
& 2.84 $\pm$ 0.96 \\

Paint-by-Example~\cite{yang2023paint}
& 4.24 $\pm$ 0.43
& 3.63 $\pm$ 0.61
& 3.24 $\pm$ 0.73
& 2.67 $\pm$ 0.66 \\

Xsyn~\cite{sun2026taming}
& 4.13 $\pm$ 0.41
& 2.67 $\pm$ 0.95
& 2.97 $\pm$ 0.80
& 2.65 $\pm$ 0.67 \\

AnyDoor~\cite{chen2024anydoor}
& 4.03 $\pm$ 0.73
& 2.60 $\pm$ 1.12
& 2.64 $\pm$ 1.01
& 3.09 $\pm$ 0.81 \\

Ours
& \textbf{4.63 $\pm$ 0.49}
& \textbf{3.85 $\pm$ 0.46}
& \textbf{3.53 $\pm$ 0.62}
& \textbf{3.13 $\pm$ 0.79} \\

\bottomrule
\end{tabular*}

\vspace{5pt}
\parbox{\linewidth}{\scriptsize
\textit{Notes.}
Values are the mean and sample standard deviation over
75 valid evaluations per method.
}

\vspace{-15pt}
\end{table}

\section{User Study}
A user study was conducted with 50 volunteers, including practitioners from related industries, students conducting relevant research, and general users. The average completion time of the questionnaire was 56 minutes and 34 seconds, with a total completion duration of 47 hours, 8 minutes, and 25 seconds. The study consisted of 30 test cases covering 15 prohibited-item categories, with two cases selected for each category. Each test case included a reference prohibited item image, a background image, a background image with the editing region annotation, and the generated results from five methods. The five generated results were presented in a randomized order for each test case.

\begin{figure*}
    \centering
    \includegraphics[width=0.95\textwidth]{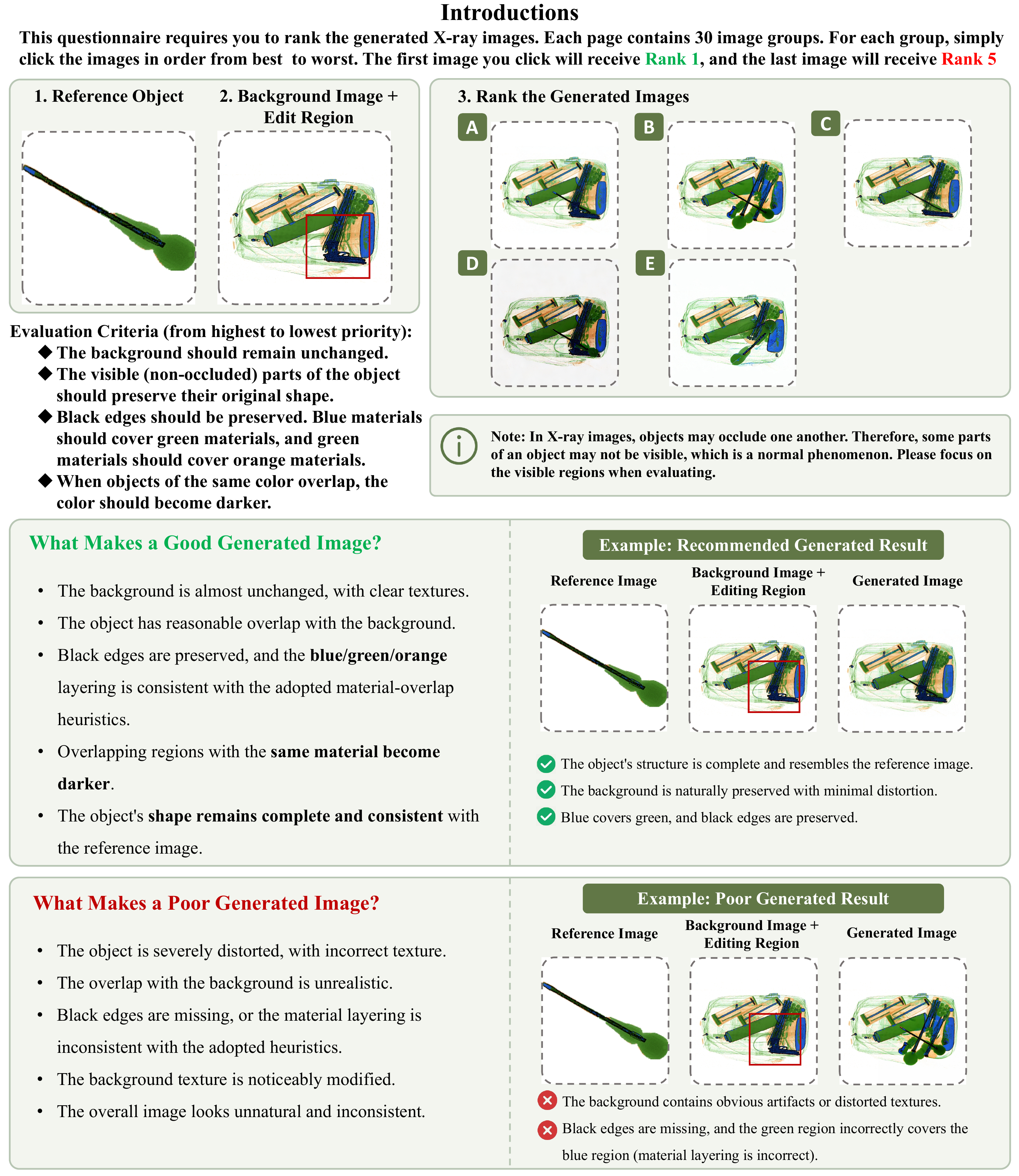}
    \caption{Illustration of the user study questionnaire and evaluation instructions. The material-ordering and darkening criteria shown in the questionnaire are empirical attenuation-inspired heuristics and do not constitute validation of physical correctness.}
    \label{fig:user_study_questionnaire}
\end{figure*}

Considering the unique imaging characteristics of X-ray security images and following the evaluation protocol of AnyDoor~\cite{chen2024anydoor}, participants were asked to rank the results of the five methods according to overall generation quality. The ranking jointly considered Perceptual Quality, Overlap Rationality, Background Preservation, and Object Fidelity. The instructions provided to participants for completing the questionnaire are illustrated in Fig.~\ref{fig:user_study_questionnaire}.

\section{Additional Qualitative Comparisons}
\begin{figure*}[t]
    \centering
    \includegraphics[width=\linewidth]{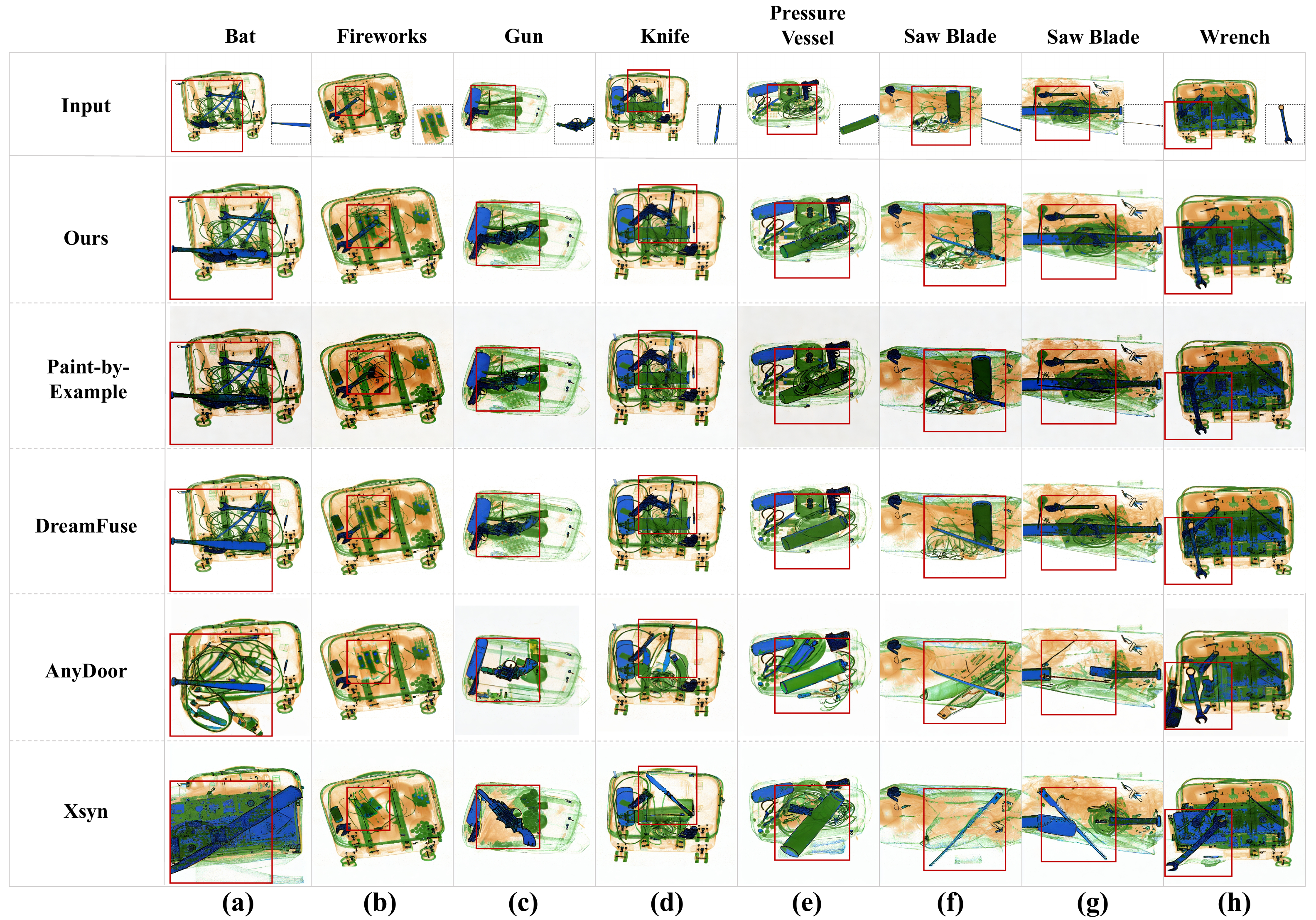}
    \caption{Additional qualitative comparison on eight representative X-ray security image cases.}
    \label{fig:add_qualitative_comparison}
\end{figure*}

More qualitative results are presented in Fig.~\ref{fig:add_qualitative_comparison}. XrayDoor provides a favorable balance among reference-object preservation, plausible overlap appearance, and background preservation in the presented examples. However, limitations still exist in several challenging cases. When the editing region contains complex background textures, the model may struggle to recover fine-grained texture details of the original background, resulting in local texture blurring and slight structural distortions, as shown in Fig.~\ref{fig:add_qualitative_comparison} (a), (e), and (f). Furthermore, when the reference prohibited items contain extremely elongated structures or complex internal texture patterns, it remains challenging to fully reconstruct their fine-grained structural details, leading to incomplete preservation of local object boundaries and texture characteristics, as shown in Fig.~\ref{fig:add_qualitative_comparison} (b), (c), (d), (g), and (h).

\begin{figure}[t]
    \centering
    \includegraphics[width=1\linewidth]{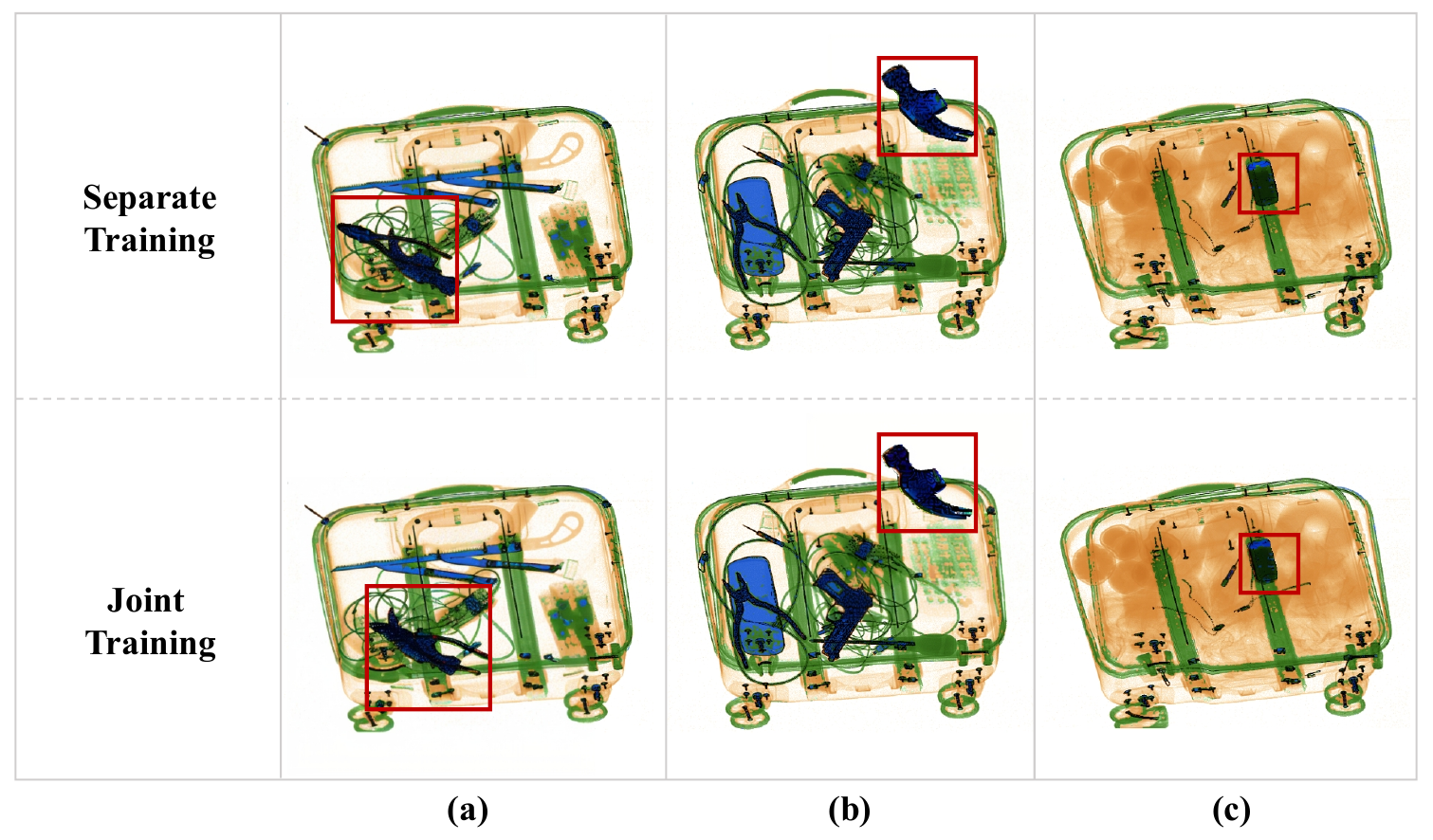}
    \caption{Qualitative comparison of different BLM training strategies.}
    \label{fig:Joint Training}
\end{figure}

\section{Additional Ablation Studies}

\subsection{Effect of Training Strategy}
\label{sec:training_strategy}
Table~\ref{tab:joint_training} compares separate and joint
BLM training within XrayDoor. This differs from Table~4 of the main paper, which evaluates insertion-layout strategies using AnyDoor as the baseline. Separate training matches joint training in FID and performs better on all remaining reported metrics. Fig.~\ref{fig:Joint Training} further provides a qualitative comparison of the generated results under the two training strategies. Compared with separate training, joint training tends to introduce noticeable edge artifacts and blurred object boundaries, resulting in degraded overall generation quality.

Our inspection of joint-training outputs reveals deviations between BLM-predicted boxes and ground-truth editing regions. Such deviations can misalign the regions used for generation and supervision, potentially introducing inconsistent spatial guidance during optimization. This provides a plausible explanation for the blurred boundaries and edge artifacts observed in Fig.~\ref{fig:Joint Training}, although the current experiments do not isolate localization errors from other effects of joint training. Together with the quantitative results, these observations motivate training BLM and the image generation model separately.
\begin{table}[t]
\centering

\scriptsize
\renewcommand{\arraystretch}{0.8}
\setlength{\tabcolsep}{1pt}
\caption{Effect of different BLM training strategies.}
\vspace{-5pt}
\begin{tabular*}{\linewidth}{@{\extracolsep{\fill}}lccccccc@{}}
\toprule
Strategy &
FID$\downarrow$ &
C-I(\%)$\uparrow$ &
D-I(\%)$\uparrow$ &
DINO(\%)$\uparrow$ &
G-I$\downarrow$ &
G-O$\downarrow$ &
XRCS$\uparrow$ \\
\midrule

Separate Training
& \textbf{2.11}
& \textbf{78.43}
& \textbf{64.17}
& \textbf{36.88}
& \textbf{31.20}
& \textbf{25.96}
& \textbf{29.02}
\\

Joint Training
& \textbf{2.11}
& 78.27
& 62.17
& 36.49
& 31.48
& 26.05
& 24.03
\\

\bottomrule
\end{tabular*}

\vspace{5pt}

\parbox{\linewidth}{\scriptsize
\textit{Notes.}
C-I/D-I/G-I/G-O denote CLIP-I, DINO-I, GMSD-I, and GMSD-O, respectively.
}

\label{tab:joint_training}

\end{table}

\begin{table}[t]
\centering

\scriptsize
\renewcommand{\arraystretch}{0.8}
\setlength{\tabcolsep}{1pt}
\caption{Comparison of image-space fusion strategies.}
\vspace{-5pt}
\begin{tabular*}{\linewidth}{@{\extracolsep{\fill}}lccccccc@{}}
\toprule
Strategy &
FID$\downarrow$ &
C-I(\%)$\uparrow$ &
D-I(\%)$\uparrow$ &
DINO(\%)$\uparrow$ &
G-I$\downarrow$ &
G-O$\downarrow$ &
XRCS$\uparrow$ \\
\midrule

CopyPaste
& 1.84
& \textbf{81.61}
& \textbf{76.88}
& \textbf{47.86}
& 32.42
& \textbf{21.24}
& 19.15
\\

Multiply
& 1.95
& 77.18
& 59.73
& 32.52
& 30.39
& 24.85
& 24.63
\\

Overlay
& \textbf{1.74}
& 76.99
& 62.96
& 31.51
& \textbf{29.65}
& 22.80
& 27.81
\\

TAF
& 2.11
& 78.43
& 64.17
& 36.88
& 31.20
& 25.96
& \textbf{29.02}
\\

\bottomrule
\end{tabular*}

\vspace{3pt}

\parbox{\linewidth}{\scriptsize
\textit{Notes.}
Multiply denotes applying multiply blending within $M_{soft}$, while Overlay denotes directly overlaying the generated image within $M_{soft}$. TAF adaptively selects reference preservation, multiplicative fusion, or background preservation using $M_{soft}$ (Eq.~(14) of the main paper). These results use BLM-predicted insertion layouts and are therefore not directly comparable with Table~5 in the main paper, which uses manually annotated layouts.}

\label{tab:fusion_strategy}
\vspace{-15pt}

\end{table}
\subsection{Effect of Fusion Strategies}

Table~\ref{tab:fusion_strategy} compares CopyPaste, multiply blending, overlay blending, and their adaptive combination in TAF. CopyPaste directly inserts the reference object using its shape mask, while the other strategies perform image-space fusion guided by $M_{\mathrm{soft}}$. All methods use the same BLM-predicted insertion layouts to evaluate the effect of different fusion strategies on generation quality.

Under the same insertion layouts and input-derived evaluation masks, TAF achieves the highest XRCS of 29.02, compared with 27.81 for Overlay, 24.63 for Multiply, and 19.15 for CopyPaste. Although CopyPaste obtains the highest CLIP-I, DINO-I, and DINO scores, TAF improves these reference-similarity metrics over both Multiply and Overlay. Its FID and GMSD scores are not uniformly better, indicating a trade-off across individual metrics. The higher XRCS therefore indicates a better balance between reference-object similarity gain and preservation of the original background, without establishing physically correct material superposition.

\subsection{Effect of Sampling Steps}
\label{sec:sampling_steps}
\begin{figure}
    \centering
    \includegraphics[width=1\linewidth]{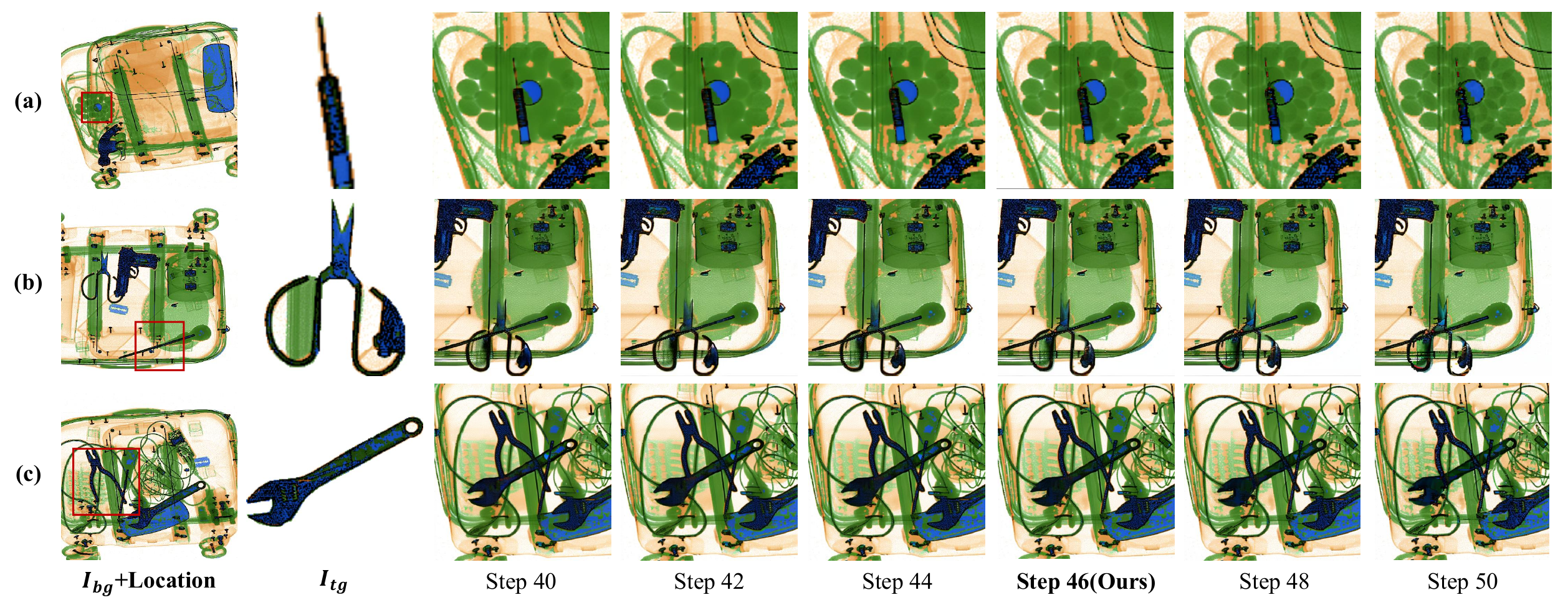}
    \caption{Qualitative comparison of generated editing regions under different diffusion sampling steps.}
    \label{fig:sampling steps}
\end{figure}

To investigate the effect of sampling steps on generation quality, we compare three representative cases in Fig.~\ref{fig:sampling steps}. Rows (a)--(c) show the background with the editing location, the reference object, and decoded editing regions obtained with 40, 42, 44, 46, 48, and 50 sampling steps, from left to right. Increasing the steps from 40 to 46 improves contour and texture preservation, whereas 50 steps introduce visible degradation in some regions. Based on this qualitative comparison, we use 46 sampling steps as the default setting.

\begin{table}[t]
\centering

\scriptsize
\renewcommand{\arraystretch}{0.8}
\setlength{\tabcolsep}{1pt}
\caption{Effect of different soft mask threshold settings.}
\vspace{-5pt}
\begin{tabular*}{\linewidth}{@{\extracolsep{\fill}}lccccccc@{}}
\toprule
Threshold &
FID$\downarrow$ &
C-I(\%)$\uparrow$ &
D-I(\%)$\uparrow$ &
DINO(\%)$\uparrow$ &
G-I$\downarrow$ &
G-O$\downarrow$ &
XRCS$\uparrow$ \\
\midrule

(0.2,0.8)
& 2.24
& \textbf{78.58}
& 62.58
& \textbf{38.14}
& 31.58
& 24.45
& 29.28
\\

(0.3,0.7)
& 2.22
& 78.34
& 62.72
& 37.14
& 31.50
& 24.29
& 29.38
\\

(0.4,0.6)
& \textbf{2.19}
& 78.13
& \textbf{62.93}
& 36.58
& \textbf{31.45}
& \textbf{24.13}
& \textbf{29.77}
\\

\bottomrule
\end{tabular*}

\vspace{3pt}

\parbox{\linewidth}{\scriptsize
\textit{Notes.}
The threshold pair represents $(t_l,t_h)$. We evaluate settings satisfying $t_l<t_h$ to retain a positive-width intermediate region and the complete three-stage fusion structure. The results are computed on the category-wise sampled 10\% subset and are therefore not directly comparable with the full-benchmark results in Table~\ref{tab:fusion_strategy}.}

\label{tab:threshold_sensitivity}
\vspace{-15pt}

\end{table}
\subsection{Hyperparameter Sensitivity Analysis}
To determine the fusion thresholds used in the main experiments, we conduct a hyperparameter sensitivity analysis during inference while retaining the complete three-stage structure of TAF. We keep the model parameters, sampling process, and other inference configurations unchanged, and vary only the fusion thresholds applied to $M_{\mathrm{soft}}$. We randomly sample 10\% of the background images from each category in the benchmark and compare three symmetric settings: $(0.2,0.8)$, $(0.3,0.7)$, and $(0.4,0.6)$. All settings satisfy $t_l<t_h$, preserving a positive-width intermediate region and the complete three-stage fusion structure.

Different threshold settings change the relative sizes of the object-preserving, multiplicative-fusion, and background-preserving regions, thereby affecting the trade-off between reference-object similarity and background preservation. As shown in Table~\ref{tab:threshold_sensitivity}, $(0.4,0.6)$ achieves the best FID, DINO-I, GMSD-I, GMSD-O, and XRCS, whereas $(0.2,0.8)$ performs better on CLIP-I and DINO. The XRCS evaluation threshold $t_{\mathrm{eval}}=0.3$ and its input-derived evaluation masks remain fixed across all settings. Since XRCS jointly evaluates reference-object similarity gain and background preservation, we set $t_l=0.4$ and $t_h=0.6$ in the main experiments.

\end{document}